\documentclass[twoside]{article}

\usepackage[preprint]{preprint2col}
\usepackage[round]{natbib}
\usepackage{times}

\usepackage{amsmath,amsfonts,bm}

\def\eqref#1{equation~\ref{#1}}
\def\1{\bm{1}}

\DeclareMathAlphabet{\mathsfit}{\encodingdefault}{\sfdefault}{m}{sl}
\SetMathAlphabet{\mathsfit}{bold}{\encodingdefault}{\sfdefault}{bx}{n}

\newcommand{\E}{\mathbb{E}}

\DeclareMathOperator*{\argmax}{arg\,max}

\usepackage{amsmath}
\usepackage{amssymb}
\usepackage{amsthm}
\usepackage{bbm}
\usepackage{array}
\usepackage{booktabs}
\usepackage{xcolor}

\usepackage{graphicx}
\usepackage{subcaption}
\usepackage{float}
\usepackage{algorithm}
\usepackage{algpseudocode}
\usepackage{multirow}

\usepackage{hyperref}
\usepackage{url}
\hypersetup{colorlinks=true,linkcolor=blue,citecolor=blue,urlcolor=blue}

\theoremstyle{plain}
\newtheorem{theorem}{Theorem}
\newtheorem{corollary}{Corollary}
\newtheorem{lemma}{Lemma}
\newtheorem{proposition}{Proposition}

\theoremstyle{definition}
\newtheorem{definition}{Definition}

\newcolumntype{C}{>{$}c<{$}}

\def\pr{{\textit Pr}}
\def\A{{\mathbf A}}
\def\a{{\mathbf a}}
\def\B{{\mathbf B}}

\def\C{{\mathbf C}}
\def\c{{\mathbf c}}

\def\E{{\mathbf E}}
\def\e{{\mathbf e}}

\def\K{{\mathbf K}}

\def\M{{\mathbf M}}

\def\O{{\mathbf O}}
\def\o{{\mathbf o}}
\def\P{{\mathbf P}}
\def\Pa{\mathrm{Pa}}
\def\pa{\mathrm{pa}}
\def\p{{\mathbf p}}

\def\s{{\mathbf s}}

\def\U{{\mathbf U}}
\def\u{{\mathbf u}}

\def\V{{\mathbf V}}
\def\v{{\mathbf v}}

\def\W{{\mathbf W}}
\def\w{{\mathbf w}}
\def\X{{\mathbf X}}
\def\x{{\mathbf x}}
\def\Y{{\mathbf Y}}
\def\y{{\mathbf y}}
\def\Z{{\mathbf Z}}

\def\CC{{\mathcal C}}

\def\cond{\,|\,}

\def\wt{\widetilde}
\def\obj{\mathrm{obj}}

\DeclareMathOperator{\anc}{ancestors}

\DeclareMathOperator*{\VV}{Vert}

\renewcommand{\argmax}{\operatornamewithlimits{arg\,max}}

\begin{document}

\runningtitle{Optimal Unit Identification}
\twocolumn[
\preprinttitle{On Identifying Optimal Units with Partially Specified Causal Models}
\preprintauthor{Haiying Huang \And Adnan Darwiche}
\preprintaddress{UCLA Computer Science Department\\
\texttt{hhaiying@ucla.edu}
\And UCLA Computer Science Department\\
\texttt{darwiche@cs.ucla.edu}}
]

\begin{abstract}
We study causal unit selection when the causal structure is available but some
model parameters are unknown. The unit selection problem aims to identify objects,
called units, that are most likely to exhibit a desired mode of behavior described
by a {\em causal} objective function. Our work is based on two observations.
First, recent work~\citep{HuangDarwiche2023UnitSelection,HuangDarwiche2024Circuits}
provides a reduction that evaluates a broad class of causal objective functions
by evaluating a classical conditional probability on an auxiliary model,
assuming the causal model parameters are fully-specified.
Second, parameters needed to {\em evaluate} the objective
function may be unnecessary for {\em optimizing} it: sometimes the optimal unit can be
uniquely determined even when the values of the objective function cannot be.
We formalize optimal-unit identifiability for {\em partially-specified} structural
causal models (SCMs) and distinguish parameters that affect objective function values
from those that can affect the optimal unit. We provide sufficient conditions
for certifying that certain model parameters are irrelevant to the optimal unit, even when
they affect unit scores, based on the SCM structure and context-specific independence (CSI) constraints.
We also provide a parametric boundary test that, for the class of objective functions and SCMs considered in this paper,
is sufficient and necessary to determine
whether the optimal unit is identifiable from the known model parameters.
Together, these results provide a framework for targeting parameter estimation
and minimizing data acquisition when building causal models for
unit selection.
\end{abstract}

\section{Introduction}\label{sec:introduction}
Reasoning about and optimizing the behavior of objects under interventions
or counterfactual scenarios has become increasingly important in many fields,
including artificial
intelligence, biology, marketing, robotics, and recommender systems~\citep{ScholkopfEtAl2021CausalRepresentation,SachsEtAl2005Protein,RzepakowskiJaroszewicz2012Uplift,AhmedEtAl2021CausalWorld,SchnabelEtAl2016Recommendations}.
The {\em unit selection} problem introduced by \citet{LiPearl2019} aims to
identify objects (e.g., people, regions, decisions, or policies) that are most likely to
exhibit a desired mode of behavior scored by a {\em causal} objective function.
For example, when a hospital tests a new treatment,
the ideal patients to target are those who would recover if
treated but not recover if untreated, known as {\em responders}. Let $U$ denote patient
characteristics, $X$ treatment, and $Y$ recovery. The probability of being
a responder is
$L(u)=\pr(Y_{X=1}=1,Y_{X=0}=0\mid U=u)$; the goal is to find the instantiation of $U$
that maximizes this score. This objective function is a special case of a
{\em benefit function}~\citep{LiPearl2019}, and more generally, a causal objective function can
be any expression involving associational, interventional,
or counterfactual probabilities.

Unit selection involves two subproblems: how to evaluate a causal objective function $L(\u)$ from available
information, and how to optimize it over units $\u$. On the evaluation side,
~\cite{LiPearl2019} introduced the benefit function
and derived bounds from observational and experimental data, 
when its exact values are not identifiable. 
Subsequent work tightened these bounds using additional information on causal graph~\citep{LiPearl2022CausalDiagram},
observational data~\citep{LiPearl2023ObservationalData},
and extended these methods to nonbinary treatments and
outcomes~\citep{LiPearl2024Nonbinary}. Related have also studied
learning benefit function bounds when data is sparse~\citep{LiEtAl2022FinitePopulation}
and applied approximate identifiability to unit selection~\citep{LiEtAl2026EpsilonIdentifiability}.
On the optimization side, ~\cite{HuangDarwiche2023UnitSelection,HuangDarwiche2024Circuits}
studies exact unit optimization when a {\em fully-specified} SCM is available.
They provide a reduction that computes a broader class of causal objective function
by computing a classical conditional probability on an auxilary model,
known as the {\em objective model}.
Unit selection then becomes a variant of the Maximum a Posteriori (MAP) problem, called Reverse-MAP (R-MAP),
which can be solved exactly by variable elimination or tractable
arithmetic circuits~\citep{HuangDarwiche2024Circuits}; see~\citep{HuangDarwiche2026Algorithmic} for a review.
However, it remains an open question whether exact optimization is still possible,
when the causal model parameters are not fully known.

This paper studies whether {\em exact} unit selection is still possible when some model
parameters are missing.
We consider a partially-specified SCM (PSCM) in which the probability mass
functions (PMFs) of many exogenous variables are unknown. Specifically,
we ask: is there a unit $\u^*$ that maximizes $L(\u)$ under \emph{every} admissible
parametrization of the missing PMFs? This is a question of {\em optimal-unit identifiability}, 
distinct from classical identifiability which asks whether each score $L(\u)$ is uniquely identifiable.
Our key insight here is that missing parameters needed to determine the scores $L(\u)$
may have no effect on which unit is optimal.
We provide systematic methods for identifying such irrelevant model parameters,
and develop a parametric test which is proved to be sufficient and necessary for
the optimal-unit identifiability under our PSCM setting.

We begin in Section~\ref{sec:technical-background} by reviewing unit selection problem
and its reduction to R-MAP. In Section~\ref{sec:optimal-unit-identifiability},
we formalize optimal-unit identifiability and
illustrate its distinction with classical, value-based identifiability
by showing how the optimal unit of $L(\u)$ can be identifiable even when its scores are
not. In Section~\ref{sec:structural-irrelevance}, we give graphical and
context-specific independence conditions for identifying that certain
parameters cannot affect the optimal unit; such parameters need not be estimated for
unit selection. 
In Section~\ref{sec:parametric-irrelevance}, we then use known model parameters to drive a parameter test
that is sufficient and necessary for whether exact unit selection is possible: agreement of the
optimal unit at finitely many deterministic parametrizations guarantees its
agreement throughout the whole parameter space.
We conclude in Section~\ref{sec:conclusion}. All proofs
are in Appendix A.

% . Finally,
% Section~\ref{sec:parametric-irrelevance} uses the known parameter values
% to develop a boundary test for optimal-unit identifiability.
% We address this question in two ways. We first derive graphical and
% context-specific independence conditions that certify when missing parameters
% cannot affect the optimal unit; such parameters need not be estimated for
% selection. We then use known parameter values to obtain an exact boundary test
% for the class of causal objectives and PSCMs considered here: agreement of the
% optimal unit at finitely many deterministic parametrizations certifies its
% agreement throughout the continuous parameter space. Section~\ref{sec:technical-background}
% reviews the objective-model reduction. Section~\ref{sec:optimal-unit-identifiability}
% formalizes optimal-unit identifiability and parameter relevance.
% Sections~\ref{sec:structural-irrelevance} and~\ref{sec:parametric-irrelevance}
% develop the structural and boundary tests, respectively.

\section{Unit Selection and Reduction to R-MAP}\label{sec:technical-background}\label{sec:background}
We assume all variables are discrete. We use uppercase letters (e.g., $X$) for variables,
lowercase letters (e.g., $x$) for their states, and bold letters (e.g., $\X$)
for sets of variables and their instantiations (e.g., $\x$). The states of a binary variable
$X$ are denoted $x$ and $x'$. We write $\Pa(X)$ for the
parents of variable $X$ in a directed acyclic graph.

\begin{figure*}[t]
 \centering
 \begin{subfigure}[b]{.18\textwidth}
  \centering
  \includegraphics[width=.83\linewidth]{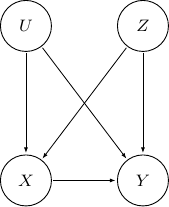}
  \caption{Original SCM $G$.}
 \end{subfigure}\hspace{1em}
 \begin{subfigure}[b]{.45\textwidth}
  \centering
  \includegraphics[width=\linewidth]{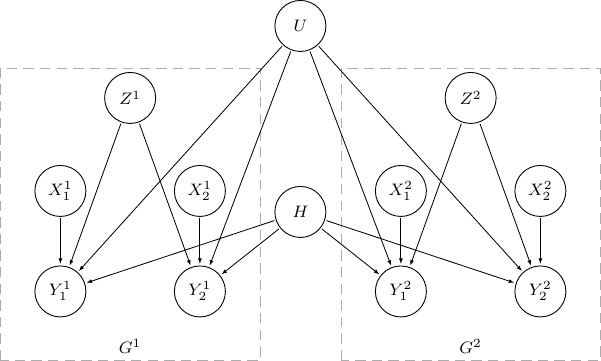}
  \caption{Objective model $G^\obj$.}
 \end{subfigure}
 \caption{Objective-model construction for the two-component benefit function discussed in the text.
 Superscripts index components, and subscripts $1$ and $2$ index the two
 intervention worlds under $X=1$ and $X=0$. The factual world is omitted
 because this benefit function has no evidence $\O^{(i)}$.}
 \label{fig:parametric-causal}
\end{figure*}

\paragraph{SCMs and Bayesian networks.}
A Bayesian network (BN) consists of a directed acyclic graph (DAG) $G$ and a
conditional probability table (CPT) for each variable $Z$, specifying
$\pr(Z\cond\Pa(Z))$. Its joint distribution factorizes as the product of these
CPTs~\citep{pearlBNbook}. 
In this paper, we use structural causal models (SCMs)
represented over a DAG: each root variable is {\em exogenous} and has a probability mass function (PMF) $\Pr(Z)$,
while each {\em endogenous} (internal) variable has a structural equation (SE) $Z=f_Z(\Pa(Z))$~\citep{pearl00b,pearl16b}.
Each equation is a deterministic CPT, with entries in $\{0,1\}$. Thus, the
SCMs considered here can be viewed as a special case of BNs.
We use $\theta$ to denote the model parameters, including the CPTs, PMFs and
structural equations.
An intervention $\X=\x$ replaces the equations for $\X$ by constants $\x$;
$\y_{\x}$ denotes the event that $\Y=\y$ in this modified model.
Counterfactual events such as $(\y_{\x},\w_{\v})$ refer to the
conjunction of two (conflicting) events $\Y=\y$ and $\W = \w$ under two interventions, $\X=\x$ and $\V=\v$,  respectively~\citep{aaai/BalkeP94}.

\paragraph{Unit selection.}
Given an SCM and a causal objective function $L(\u)$, unit selection seeks
\(
 \u^*\in\argmax_{\u}L(\u),
 \label{eqn:objective-function}
\)
where $\U$ is a designated set of unit variables and $\u$ is an instantiation of $\U$.
For binary treatment $X$ and outcome $Y$, the benefit function of
\citet{LiPearl2019} scores the four response types:
\begin{equation}
\begin{aligned}
 L(\u)={}&\beta_{1}\pr(y_x,y'_{x'}\mid\u)
          +\beta_{2}\pr(y_x,y_{x'}\mid\u)\\
        &+\beta_{3}\pr(y'_x,y'_{x'}\mid\u)
          +\beta_{4}\pr(y'_x,y_{x'}\mid\u).
\end{aligned}
\label{eq:benefit-function}
\end{equation}
The coefficients $\beta_i$ are the benefits assigned to responders, always-takers,
never-takers, and contrarians, respectively. We consider the more general
class studied by \citet{HuangDarwiche2023UnitSelection}:
\begin{equation}
 L(\u)=\sum_{i=1}^{n}\alpha_i\,
 \pr_\theta\bigl(\y^{(i)}_{\x^{(i)}},
 \w^{(i)}_{\v^{(i)}}\mid\o^{(i)},\u\bigr).
 \label{eq:causal-objective-class}
\end{equation}
Here $\X^{(i)},\V^{(i)}$ are treatment variables, $\Y^{(i)},\W^{(i)}$ are outcome
variables, $\O^{(i)}$ are evidence variables, and $\alpha_i$ are fixed
coefficients. Each component $\pr_\theta\bigl(\y^{(i)}_{\x^{(i)}},
 \w^{(i)}_{\v^{(i)}}\mid\o^{(i)},\u\bigr)$ shares the same unit
variables but may use different variables for treatments, outcomes, and evidence. 
% Empty sets allow observational and interventional probabilities as special cases.
% All conditioning events are assumed to have positive probability.

\paragraph{Objective model.}
The reduction introduced in~\citep{HuangDarwiche2023UnitSelection} allows one to
compute a causal objective function $L$ in Equation~\ref{eq:causal-objective-class}
by computing a classical conditional probability on an auxiliary model, called the {\em objective model}.
The reduction has two steps. First, it represents each component $\pr_\theta\bigl(\y^{(i)}_{\x^{(i)}},
 \w^{(i)}_{\v^{(i)}}\mid\o^{(i)},\u\bigr)$ on a multi-world model $G^{(i)}$~\citep{ijcai/AvinSP05}:
Create a factual copy of the SCM and two intervention copies, sharing all
exogenous variables. In the intervention copies, remove incoming edges to
$\X^{(i)}$ and $\V^{(i)}$ and set them to $\x^{(i)}$ and $\v^{(i)}$.
Within $G^{(i)}$, we write $Z_j^{(i)}$ for a copy of
$Z$, where superscript $i$ indexes the component and subscript $j=1,2,3$ indexes the factual world
and the two intervention worlds.\footnote{An index is suppressed when copies of variable are
shared, e.g., for a unit variable; unneeded worlds for the query may be omitted.}

Next, combine these models $G^{(i)}$ into the \emph{objective model}
$G^\obj=\langle G,L\rangle$ (Figure~\ref{fig:parametric-causal})
by sharing unit variables $\U$.
Root unit variables are directly shared across components; for internal unit variables,
add an auxiliary node to enforce agreement of their values.\footnote{For
how internal unit variables are handled, see Definition 2 of~\citep{HuangDarwiche2026Algorithmic}.}
Finally, add a mixture root $H$ with $\pr(H=i)=\alpha_i$ as parents of all outcome nodes $\Y^{(i)},\W^{(i)}$.
For details of this construction, see Definition~2 in \citep{HuangDarwiche2023UnitSelection}.
Consequently, optimizing $L(\u)$ on the original SCM is equivalent to
optimizing a classical probability of the form $\pr(\e_1\cond\u,\e_2)$
on the objective model $G^\obj$, which is called Reverse-MAP (R-MAP).
The resulting R-MAP query has variable sets
\begin{equation}
\begin{aligned}
 \E_1&=\bigcup_i\bigl(\Y_2^{(i)}\cup\W_3^{(i)}\bigr),\\
 \E_2&=\bigcup_i\bigl(\X_2^{(i)}\cup\V_3^{(i)}\cup\O_1^{(i)}\bigr),
\end{aligned}
\label{eq:objective-rmap-sets}
\end{equation}
with instantiations $\e_1,\e_2$ taken from the objective.

For example, consider the SCM in Figure~\ref{fig:parametric-causal}(a) and a benefit function with two components:
$L(u)=\tfrac23\pr(y_x,y'_{x'}\mid u)+\tfrac13\pr(y_x,y_{x'}\mid u)$.
Figure~\ref{fig:parametric-causal}(b) gives the corresponding objective model,
whose two components share $U$.
Here $\e_1$ sets $Y_1^{(1)}=Y_1^{(2)}=Y_2^{(2)}=1$ and $Y_2^{(1)}=0$,
while $\e_2$ sets $X_1^{(1)}=X_1^{(2)}=1$ and
$X_2^{(1)}=X_2^{(2)}=0$. Thus $L(u)=\pr^\obj(\e_1\mid U=u,\e_2)$.

\paragraph{Solving R-MAP.}
The unit-selection problem therefore reduces to
\(
 \argmax_{\u}\pr^\obj(\e_1\cond\u,\e_2).
 \label{eqn:benefit-ang}
\)
Unlike classical MAP, R-MAP optimizes over variables after the conditional operator. Its score is the ratio
$\pr^\obj(\u,\e_1,\e_2)/\pr^\obj(\u,\e_2)$, whose denominator also
depends on $\u$. The \texttt{RMAP\_VE} algorithm computes these two marginals
using synchronized variable-elimination runs, combines their factors by
division, and maximizes over the unit variables~\citep{HuangDarwiche2023UnitSelection}.
A circuit-based method supports exact optimization after compiling the
objective model into tractable arithmetic circuits~\citep{HuangDarwiche2024Circuits}.
Both approaches assume fully-specified model parameters; the following
sections study what can be determined when some parameters are missing.

\section{Optimal-Unit Identifiability}\label{sec:optimal-unit-identifiability}
\begin{figure*}[t]
 \centering
 \begin{subfigure}[b]{.29\textwidth}
  \centering
  \includegraphics[width=.82\linewidth]{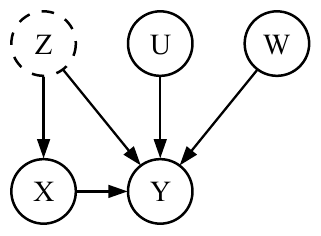}
  \caption{Causal graph.}
 \end{subfigure}\hfill
 \begin{subfigure}[b]{.34\textwidth}
  \centering
  {\small\setlength{\tabcolsep}{4pt}\renewcommand{\arraystretch}{1.1}
  \begin{tabular}{c|c}
   \toprule
   $Z$ & $\pr(Z)$\\\midrule
   $0$ & $1-\theta$\\
   $1$ & $\theta$\\\bottomrule
  \end{tabular}\hspace{.35em}
  \begin{tabular}{c|c}
   \toprule
   $W$ & $\pr(W)$\\\midrule
   $0$ & $0.7$\\
   $1$ & $0.3$\\\bottomrule
  \end{tabular}}
  \caption{Exogenous PMFs.}
 \end{subfigure}\hfill
 \begin{subfigure}[b]{.35\textwidth}
  \centering
  {\small\setlength{\tabcolsep}{4pt}\renewcommand{\arraystretch}{1.1}
  \begin{tabular}{cc|cc}
   \toprule
   \multicolumn{2}{c|}{$(Z,W)$} & \multicolumn{2}{c}{$f_Y(U,x,Z,W)$}\\
   $Z$ & $W$ & $U=0$ & $U=1$\\\midrule
   $0$ & $0$ & $0$ & $x$\\
   $0$ & $1$ & $x$ & $1$\\
   $1$ & $0$ & $1$ & $0$\\
   $1$ & $1$ & $0$ & $x$\\\bottomrule
  \end{tabular}}
  \caption{Known SE of $Y$.}
 \end{subfigure}
 \caption{A PSCM with objective function $L(u) = \pr(\text{responder} \cond u)$. Node $Z$ has an unknown PMF $\pr(Z)$, which prevent us from identifying the value of $L(u)$. However, the optimal unit $U=1$ can be uniquely identified regardless of $\pr(Z)$.}
 \label{fig:optimal-unit-example}
\end{figure*}

\subsection{Two Levels of Identifiability for Causal Objective Functions}
\label{sec:two-identifiability-problems}
We start by formulating the optimal-unit identifiability problem,
which is concerned with whether the optimal unit of a causal objective function $L(\u)$
can be uniquely determined from the available information.
Given a fully-specified SCM, we can obtain the point values of any causal objective function.
% Recent work~\citep{HuangDarwiche2023UnitSelection,HuangDarwiche2024Circuits,HuangDarwiche2026Algorithmic}
% also provides exact algorithms for finding the optimal units of a broad class of objective functions
% from fully-specified SCMs. 
In practice, the data is usually not sufficient to learn all parameters of an SCM.
In this paper, we consider a partially-specified SCM (PSCM) setting where the causal graph $G$ and all
structural equations (SEs) of endogenous variables are known, but the PMFs of {\em some} exogenous variables are missing.
This problem setting is also consistent with prior work~\citep{ZaffalonEtAl2024CounterfactualBounds,HuberEtAl2023TractableBounding}.
Partition the variables in $G$ into $\K \cup \M$, where $\M$ is the set of exogenous variables whose PMFs are missing
and $\K$ are the remaining variables. We use $\theta_\K$ for the known PMF and SE parameters for variables $\K$. We use $\theta_\M$ for the missing PMF parameters for variables $\M$, and $\Omega_\M$ for their admissible parameter space.
Each $\theta_{\M}\in\Omega_{\M}$ induces a fully-specified SCM and
a score $L_{\theta_{\M}}(\u)$ for every unit $\u$.

Given a causal objective function $L(\u)$ and a particular parametrization $\theta_\K$ of variables $\K$, the classical identifiability problem asks whether
any two models over $G$ that agree on known parameters $\theta_\K$ also yield the same score $L(\u)$ for every unit $\u$.

\begin{definition}[Value identifiability]
\label{def:value-identifiability}
An objective function $L$ is \emph{identifiable} with respect to $\langle G, \theta_\K \rangle$ if,
for any two parametrizations $\theta_\M^1,\theta_\M^2\in\Omega_\M$ and every unit $\u$,
$L_{\theta_\M^1}(\u)=L_{\theta_\M^2}(\u)$.
\end{definition}

Value identifiability determines every score $L(\u)$, whereas unit selection
requires only a maximizing unit. This motivates us to introduce a second notion
that directly targets the optimal unit.
\begin{definition}[Optimal-unit identifiability]
\label{def:unit-select-id-problem}
The optimal unit of an objective function $L$ is \emph{identifiable} with respect to $\langle G, \theta_\K \rangle$ if there exists a unit $\u^*$ such that
$\u^* \in\argmax_\u L_{\theta_\M}(\u)$ for every $\theta_\M\in\Omega_\M$.
\end{definition}
Value identifiability implies optimal-unit identifiability, but the
converse fails: the following example make this distinction meaningful by showing
the optimal unit $\u^*$ can be uniquely determined from a PSCM,
while the objective function values cannot be.

\paragraph{Motivating example.}
Consider a PSCM in Figure~\ref{fig:optimal-unit-example} where $X$ is treatment, $Y$ is outcome, and $U$ is patient characteristics (unit variable).
Consider the causal objective function
$L_\theta(u)=\pr_\theta(y_x,y'_{x'}\mid u)$,
where our goal is to select the patient group $u$ who are mostly likely to benefit from the treatment $X$.
Suppose variable $Z$ has unknown PMF with missing parameter $\theta$, and all other model
parameters are known as shown in Figure~\ref{fig:optimal-unit-example}(b) and (c).\footnote{
The PMF of $U$ and the SE of $X$ are omitted, since they are irrelevant to our query.
}

From the known SE of $Y$, a patient in group $u=0$ becomes a responder $Y \Leftrightarrow X$ only when $(Z,W)=(0,1)$;
a patient in group $u=1$ becomes a responder $Y \Leftrightarrow X$ when $(Z,W)=(0,0)$ or $(1,1)$.
Hence, the two scores are $L_\theta(0)=\pr(z',w)=0.3(1-\theta)$ and
$L_\theta(1)=\pr(z',w')+\pr(z,w)=0.7-0.4\theta$.
Neither score is identifiable, since both depend on the missing parameter $\theta$. However,
\(
L_\theta(1)-L_\theta(0)=0.4-0.1\theta\geq 0.3
\)
for every $\theta\in[0,1]$, so $u=1$ is always the optimal unit.
Therefore, although the missing PMF of $Z$ prevents us from identifying the exact values of $L(u)$, we are able to uniquely identify the optimal unit $U=1$.

\subsection{Parameter Relevance to Values versus Relevance to Optimal Units}
\label{sec:parameter-relevance}

The two levels of identifiability suggests two corresponding notions of parameter relevance:
model parameters that affect the objective function values $L(\u)$ and model parameters that
can affect the optimal unit  $\u^*$. In the patient selection example of Figure~\ref{fig:optimal-unit-example}, the missing PMF of $Z$ can change the unit scores $L(\u)$ but not the optimal unit.
This raises a more fine-grained question:
whether a particular subset of the missing parameters $\theta_\A \in \theta_\M$ is always irrelevant to the optimal unit, no matter how the remaining missing parameters are parametrized.

Partition variables $\M$ into disjoint subsets $\A$ and $\B$ and let $\theta_\M=(\theta_\A,\theta_\B)$, where $\theta_\A$  and $\theta_\B$ are the missing PMF parameters for variables $\A$ and $\B$, respectively.
Since $\theta_\A$ and $\theta_\B$ can vary independently over $\Omega_\M=\Omega_\A\times\Omega_\B$,
We ask whether varying $\theta_\A$ can change the objective function value or the
optimal unit, regardless of how the remaining
$\theta_\B$ are parametrized.

\begin{definition}[Value relevance]
\label{def:value-irrelevance}
The missing parameters $\theta_\A$ are \emph{value-irrelevant} to $L$ with
respect to $\langle G,\theta_\K\rangle$ if, for every
$\theta_\B\in\Omega_\B$, every
$\theta_\A^1,\theta_\A^2\in\Omega_\A$, and every unit $\u$,
\[
 L_{\theta_\A^1,\theta_\B}(\u)
 = L_{\theta_\A^2,\theta_\B}(\u).
\]
Otherwise, $\theta_\A$ are \emph{value-relevant} to $L$.
\end{definition}

\begin{definition}[Argmax relevance]
\label{def:argmax-irrelevance}
The missing parameters $\theta_\A$ are \emph{argmax-irrelevant} to $L$
with respect to $\langle G,\theta_\K\rangle$ if, for every
$\theta_\B\in\Omega_\B$ and every
$\theta_\A^1,\theta_\A^2\in\Omega_\A$,
\[
 \argmax_\u L_{\theta_\A^1,\theta_\B}(\u)
 =
 \argmax_\u L_{\theta_\A^2,\theta_\B}(\u).
\]
Otherwise, $\theta_\A$ are \emph{argmax-relevant} to $L$
\end{definition}

Value irrelevance implies argmax irrelevance, but the converse is not true.
Optimal-unit identifiability (Definition~\ref{def:unit-select-id-problem})
asks whether there is a unit that remains optimal as all missing
parameters $\theta_\M$ vary.
Parameter relevance (Definition~\ref{def:argmax-irrelevance}) instead asks:
as a subset $\theta_\A$ vary, whether the optimal unit remains unchanged for \emph{any}
parametrization of the remaining missing parameters $\theta_\B$.
If we have a systematic way for testing parameter relevance, it
allows us to simplify the optimal-unit identifiability problem:
if $\theta_\A$ is argmax-irrelevant to $L$, we may fix it to any admissible parametrization
and test optimal-unit identifiability over $\theta_\B$ alone.
We can repeating this step for other irrelevant subsets of $\theta_\M$,
reducing the space of missing parameters that must be considered.

In Section~\ref{sec:structural-irrelevance}, we provide sufficient conditions
for certifying parameter irrelevance based on the causal graph and CSI constraints.
When these tests are inconclusive,
Section~\ref{sec:parametric-irrelevance} uses the known parameters
$\theta_\K$ to test whether the optimal unit remains unchanged across
admissible parametrizations of $\theta_\M$. Both approaches apply to
causal objective functions through their reduction to R-MAP queries,
as reviewed in Section~\ref{sec:background}.

\section{Identifying Parameter Irrelevance using Causal Graph and CSI constraints}
\label{sec:structural-irrelevance}
In this section, we introduce efficient methods for testing
parameter irrelevance to the optimal unit (Definition~\ref{def:argmax-irrelevance}) using 
only the graphical structure and context-specific independence (CSI) information.
We start in Section~\ref{sec:dsep-certificate} with a d-separation certificate
for R-MAP queries on ordinary Bayesian networks (BNs), without invoking
causality. We then lift this certificate to causal unit selection in Section~\ref{sec:lifted-dsep-certificate}, through the
reduction to R-MAP on an objective model as reviewed in Section~\ref{sec:technical-background}.
We also incorporate CSI information by applying
the certificate to context-specific graphs.
We finally note two standard cases of value irrelevance, which implies
argmax irrelevance in Appendix~\ref{app:value-irrelevance-proofs}.
All results in this section provide sufficient but not necessary conditions:
passing a test guarantees that a parameter block can be safely ignored for the
purpose of unit optimization, whereas failing a test does not necessarily imply
this parameter block is relevant.

\subsection{A D-Separation Certificate for R-MAP}
\label{sec:dsep-certificate}
Let \(G\) be a Bayesian network (BN), and consider the R-MAP query
\(\argmax_{\u}\ \pr(\e_1\cond \u,\e_2)\)
where variables \(\U,\E_1,\E_2\) are pairwise disjoint.
We start by considering a single varying CPT.
Let \(Z\) be a variable outside \(\U\cup\E_1\cup\E_2\) with parents \(\P\),
whose CPT \(\theta_{Z\mid\P}\) is allowed to vary.
The first question is whether we can identify cases in which the CPT of \(Z\)
may {\em change the unit scores without changing the optimal unit},
by using only the graphical structure of \(G\).
We use \(\perp_G\) to denote d-separation in \(G\)~\citep{pearlBNbook}.
% \footnote{We adopt the standard positivity convention whenever a displayed
% ratio or conditional probability is used.}

\begin{theorem}[D-separation certificate]
Let \(\pr\) and \(\wt{\pr}\) be two distributions induced by the same BN $G$,
where \(\wt{\pr}\) is obtained from \(\pr\) by changing the CPT of variable $Z$ from \(\theta_{Z\mid\P}\)
to \(\wt{\theta}_{Z\mid\P}\). Consider an R-MAP query
\(\argmax_{\u}\ \pr(\e_1\cond \u,\e_2)\).
\label{thm:dsep-rmap}
If
\begin{equation}
    Z \perp_G \U \cond \E_1\cup\E_2
    \qquad\text{and}\qquad
    Z \perp_G \U \cond \E_2,
    \label{eq:dsep-two-contexts}
\end{equation}
then there is a constant \(c>0\), independent of \(\u\), such that
\(\wt{\pr}(\e_1\cond\u,\e_2)=c\,\pr(\e_1\cond\u,\e_2)\)
for every unit \(\u\). As a result, the CPT
\(\theta_{Z\mid\P}\) is argmax-irrelevant to the R-MAP query.
\end{theorem}

The theorem shows that if \(Z\) is d-separated from \(\U\) under both
\(\E_1\cup\E_2\) or \(\E_2\), then the CPT of \(Z\) multiplies
every unit score by the same positive constant and therefore cannot change
which unit maximizes the score.
The proof is provided in Appendix~\ref{app:dsep-certificate-proof} and further
shows that $c=\wt{\pr}(\e_1\cond\e_2)/\pr(\e_1\cond\e_2)$.

% A small BN example.
\begin{figure}[t]
    \centering
    \includegraphics[width=.62\columnwidth]{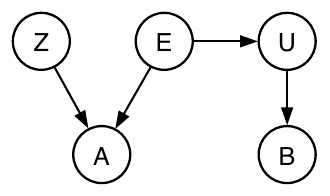}
    \caption{A BN in which the CPT of \(Z\) is value-relevant but
    argmax-irrelevant for query
    \(\argmax_u\pr(a,b\mid u,e)\).}
    \label{fig:rmap-dsep-example}
\end{figure}

For a simple example, consider Figure~\ref{fig:rmap-dsep-example} and the query
\(\argmax_u\pr(a,b\cond u,e)\).
Here \(Z\perp_G U\mid E\) and \(Z\perp_G U\mid A,B,E\),
so Theorem~\ref{thm:dsep-rmap} applies.
The conclusion can also be seen directly from
\(\pr(a,b\cond u,e)=\pr(a\cond e)\pr(b\cond u)\).
Changing \(\theta_{Z\mid\P}\) can affect only the first factor (which is independent of the value of $u$) and hence
may change the score of every unit, but it cannot change which unit maximizes the
score.

\subsection{Lifting the Certificate to Causal Unit Selection}
\label{sec:lifted-dsep-certificate}

We next lift the certificate in Theorem~\ref{thm:dsep-rmap} from ordinary R-MAP
queries to unit selection. The reduction discussed in
Section~\ref{sec:technical-background} reduces a causal objective function on an SCM
into an equivalent R-MAP query on the corresponding objective model. Therefore,
an R-MAP certificate on the graph of the objective model immediately yields a certificate for
the original unit-selection problem.

We use the objective model and R-MAP variable sets introduced in Section~\ref{sec:technical-background}.
Consider a variable \(Z\) in SCM \(G\) whose PMF is unknown.
As discussed in Section~\ref{sec:optimal-unit-identifiability}, we require
\(Z\) to be a root variable.
If \(Z\notin\U\), it has \(n\) copies in the objective model \(G^\obj\),
denoted by
\(
Z^{(1)},\ldots,Z^{(n)}.
\)
Changing the PMF \(\theta_Z\) in \(G\) will change the CPTs of all
these copies in \(G^\obj\).\footnote{
If \(Z\in\U\), it has only one copy in \(G^\obj\). Its PMF cancels from
the conditional probability \(\pr(\e_1 \cond \u, \e_2)\), so it is value-irrelevant, which
is a simpler case stated in Proposition~\ref{prop:root-unit-value-irrelevance}
in Appendix~\ref{app:value-irrelevance-proofs}.
}

\begin{theorem}[D-separation certificate for unit selection]
\label{thm:lifted-dsep}
Let \(\theta\) and \(\wt\theta\) be two parametrizations of the same SCM
\(G\) that differ only in the PMF of an exogenous variable \(Z\notin\U\), from \(\theta_Z\) to \(\wt{\theta}_Z\).
Consider a causal objective function \(L(\u)\) in Equation~\ref{eq:causal-objective-class} and
let \(G^\obj\) be the objective model for \(\langle G,L\rangle\), in which nodes
\(
Z^{(1)},\ldots,Z^{(n)}
\)
are copies of \(Z\) and variables \(\E_1\) and \(\E_2\) in the resulting R-MAP
query are given by Equation~\ref{eq:objective-rmap-sets}.

If, for every
\(i=1,\ldots,n\),
\begin{equation}
Z^{(i)}
\perp_{G^\obj}
\U
\cond
\E_1\cup\E_2
\qquad\text{and}\qquad
Z^{(i)}
\perp_{G^\obj}
\U
\cond
\E_2,
\label{eq:lifted-dsep}
\end{equation}
then there is a constant \(c>0\), independent of \(\u\), such that
\(L_{\wt{\theta}}(\u)=c\,L_\theta(\u)\) for every unit \(\u\).
Consequently,
\(
\argmax_{\u}L_{\wt{\theta}}(\u)
=
\argmax_{\u}L_\theta(\u),
\)
so \(\theta_Z\) is argmax-irrelevant to the causal objective.
\end{theorem}

This theorem allows us to tell the argmax irrelevance of
some PMFs in $G$ by checking on its corresponding objective
graph $G^\obj$.
An example of Theorem~\ref{thm:lifted-dsep} is given in Appendix~\ref{app:lifted-dsep-example}; its proof is in Appendix~\ref{app:lifted-dsep-proof}.

Context-specific independence (CSI) can make a variable independent of some of
its parents at particular values of its other parents,
allowing additional edges to be removed before applying Theorem~\ref{thm:lifted-dsep}.
Previous work~\citep{tikka2019identifying,ChenDarwiche2026Granularity} has used such context-dependent graph reduction
to improve causal-effect identifiability.
Here, we use these reductions when the graph alone cannot establish
parameter irrelevance.

\paragraph{CSI and context-specific graphs.}
Following \citet{Boutilier1996CSI}, we consider local CSI statements of the form
\(X\perp\Y\cond\Z,\C=\c\), where
\(\Pa(X)=\Y\cup\Z\cup\C\) and \(\Y,\Z,\C\) partition the parents of \(X\).
This states that \(X\) is independent of \(\Y\), under every value of \(\Z\)
and the {\em specific} value \(\c\) of \(\C\).
For an SCM, this constrains the structural equation:
\(f_X(\Y,\Z,\C=\c)\) must be constant in \(\Y\).
The edges from \(\Y\) to \(X\) are then \emph{vacuous} in context \(\c\).
Deleting vacuous edges and applying d-separation to the resulting graph is
the CSI-separation method introduced in \citet[Definition~2.3]{Boutilier1996CSI}.
In this work, given a set of CSI constraints \(\CC\) and a query context \(\s\),
we use a {\em context-specific graph} (CSI-graph) \(G_\CC\) obtained by deleting the edges
\(\Y\to X\) for each constraint in \(\CC\) whose context \(\c\) is contained in the
query context, \(\c \subseteq \s\).

\begin{figure*}[t]
 \centering
 \begin{subfigure}[t]{.22\textwidth}
  \centering
  \parbox[c][1.08in][c]{\linewidth}{\centering
   \includegraphics[height=1.08in,width=\linewidth,keepaspectratio]{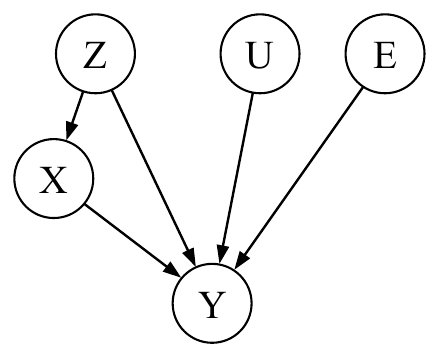}}
  \caption{Original SCM \(G\).}
 \end{subfigure}\hfill
 \begin{subfigure}[t]{.38\textwidth}
  \centering
  \parbox[c][1.08in][c]{\linewidth}{\centering
   \includegraphics[width=\linewidth,keepaspectratio]{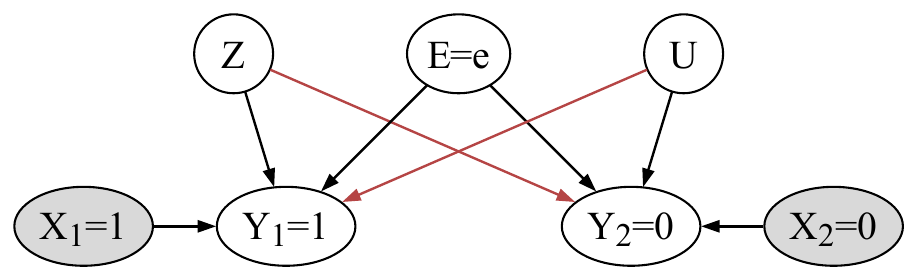}}
  \caption{Objective graph \(G^\obj\).}
 \end{subfigure}\hfill
 \begin{subfigure}[t]{.38\textwidth}
  \centering
  \parbox[c][1.08in][c]{\linewidth}{\centering
   \includegraphics[width=\linewidth,keepaspectratio]{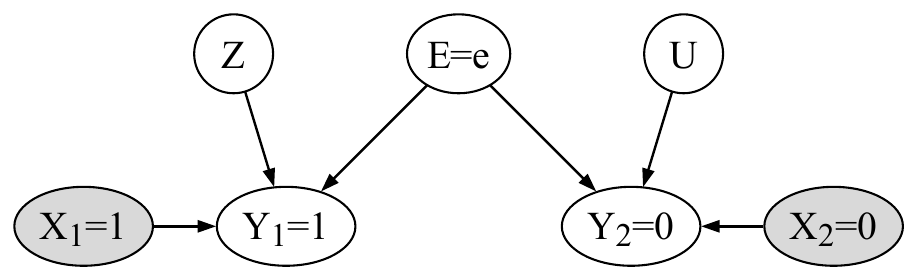}}
  \caption{CSI graph \(G^{\obj}_\CC\).}
 \end{subfigure}
 \caption{CSI makes Theorem~\ref{thm:lifted-dsep} applicable to the causal objective \(L(u)=\pr(y_x,y'_{x'}\cond e,u)\). The intervention
 contexts \(x_1\) and \(x'_2\) make the red edges in (b) vacuous; deleting them
 yields (c), which certifies argmax irrelevance of \(\theta_Z\).}
 \label{fig:csi-running}
\end{figure*}

\paragraph{Running example.}
Consider the SCM \(G\) in Figure~\ref{fig:csi-running}(a),
with unit variable \(U\), treatment \(X\), outcome \(Y\), and evidence variable \(E\).
Variable \(Z\) confounds \(X\) and \(Y\) and the PMF of \(Z\) is unknown.
Consider the response-type objective
\(L(u)=\pr(y_x,y'_{x'}\cond e,u)\), and suppose $Y$ satisfies
the CSI constraints \(Y\perp U\cond x,Z,E\) and
\(Y\perp Z\cond x',U,E\).
In the two intervention worlds, context \(x\) removes \(U\to Y_1\),
while context \(x'\) removes \(Z\to Y_2\).
These are the red edges in Figure~\ref{fig:csi-running}(b); deleting them
yields the context-specific objective graph in Figure~\ref{fig:csi-running}(c).
Its R-MAP query is
\(\argmax_u\pr^\obj(y_1,y'_2\cond x_1,x'_2,e,u)\).
With \(\E_1=\{Y_1,Y_2\}\) and \(\E_2=\{X_1,X_2,E\}\), the context-specific objective graph
\(G^{\obj}_\CC\) satisfies
\(Z\perp_{G^{\obj}_\CC}U\cond\E_1\cup\E_2\) and
\(Z\perp_{G^{\obj}_\CC}U\cond\E_2\).
The CSI certificate below therefore certifies argmax irrelevance of
\(\theta_Z\), even though it may affect the objective values of units.
In contrast, the unreduced objective graph in Figure~\ref{fig:csi-running}(b) fails the first
d-separation condition because conditioning on \(Y_1\) opens
\(Z\to Y_1\leftarrow U\).

We next state the general result using a CSI-graph.
For the causal objective \(L(\u)\) in Equation~\ref{eq:causal-objective-class},
the context available for edge deletion is the assignment $\s=\e_2$ in
the resulting R-MAP query. By Equation~\ref{eq:objective-rmap-sets},
this includes the relevant treatment and evidence values in the objective.

\begin{corollary}[CSI certificate]
\label{cor:csi-certificate}
Under the assumptions of Theorem~\ref{thm:lifted-dsep},
let $Z$ be an exogenous variable in $G$, and $\CC$ be a set of CSI constraints.
Let $G^\obj_\CC$ be the context-specific graph obtained from $G^\obj$
under the query context $\s=\e_2$.
If both d-separation conditions in Equation~\ref{eq:lifted-dsep} hold
in $G^\obj_\CC$ for every copy $Z^{(i)}$ of $G$, then $\theta_Z$ is
argmax-irrelevant to $L(\u)$.
\end{corollary}

This corollary combines Theorem~\ref{thm:lifted-dsep} with the CSI edge-deletion method.
The proof is in Appendix~\ref{app:csi-certificate-proof}.

\paragraph{Direct value-irrelevance certificates.}
Two common cases leave every unit score unchanged: a CPT outside the
ancestral closure of the R-MAP query variables can be pruned, and the PMF of
an exogenous unit variable cancels upon conditioning on that unit. Both are
therefore argmax-irrelevant. Formal statements and proofs are in
Appendix~\ref{app:value-irrelevance-proofs}.

\ifdefined\structuralexpanded
\paragraph{Suggested order of application.}
Given a missing parameter block, first apply ancestral pruning and root-unit
cancellation; a successful test establishes value irrelevance.  Otherwise,
test Theorem~\ref{thm:dsep-rmap} on the objective graph and then on any
sound CSI reductions activated by the evidence.  Passing either latter test
establishes argmax irrelevance, after which value relevance may be checked by
comparing two admissible completions.  Failure of every test is inconclusive:
the certificates are sufficient, not necessary.
\fi

\section{Optimal Unit Identification from Known Parameters}
\label{sec:parametric-irrelevance}
The tests in Section~\ref{sec:structural-irrelevance} identify model parameters
whose irrelevance to the optimal unit follows from graphical structure or CSI constraints.
Known parameter values can be used to further imply such irrelevance when these tests are inconclusive.
In Section~\ref{sec:boundary-rmap}, we identify a subclass of \mbox{R-MAP problems} on partially-specified BNs, for which
the optimal unit is identifiable {\em if and only if} every {\em boundary parametrization} of the unknown CPTs
gives the same optimal unit.
In Section~\ref{sec:boundary-unit-selection}, we then show that the causal objective functions and PSCMs
considered in this paper fall into this class of R-MAP problems through the reduction in Section~\ref{sec:technical-background}.
This allows us to characterize cases when, given a unit selection query, the optimal unit
can be {\em exactly} computed from a model whose parameters are incomplete,
and provide an algorithm that accomplishes such computation.
% We finally show in Section~\ref{sec:parametric-pipeline} \adnan{broken link} how the tests in Section~\ref{sec:structural-irrelevance}
% can be combined with the parametric boundary test developed in this section to make this identifiability procedure more efficient.

\subsection{A Boundary Test for R-MAP}
\label{sec:boundary-rmap}

Consider a BN $G$ over variables $(\K,\M)$, with known CPTs
$\theta_{\K}$ and missing CPTs $\theta_{\M}$.
Let $\Omega_Z$ denote the space of admissible CPTs for variable $Z$\footnote{For a variable $Z$ with $k$ states and parents $\P$,
its CPT $\theta_{Z\mid\P}$ contains one row for each parent instantiation $\p$. Each row $\theta_{Z\mid\p}$ is a probability vector in the simplex
$\Delta_{k-1}={(p_1,\ldots,p_k)\geq0,\ \sum_i p_i=1}$. Therefore, $\Omega_Z=\prod_{\p}\Delta_{k-1}$.}
and let $\Omega_\M=\prod_{Z\in\M}\Omega_Z$ be their joint parameter space.
For an R-MAP query $\argmax_\u\pr(\e_1\mid\u,\e_2)$, we ask whether
there exists a unit $\u^*$ that remains optimal for every $\theta_\M\in\Omega_\M$.
Conceptually, this question could be
answered by enumerating every possible parametrization
$\theta_\M \in \Omega_\M$, solving R-MAP on every completed 
BN $G_{\theta_\M}$ using an existing algorithm in~\citep{HuangDarwiche2023UnitSelection,HuangDarwiche2024Circuits}.
However, $\Omega_\M$ is continuous.

A {\em boundary parametrization} makes every missing CPT deterministic,
with entries in $\{0,1\}$. These parametrizations form the finite vertex
set $\VV(\Omega_\M)$.
We show that, under some useful graphical conditions, agreement on the optimal unit
at these vertices is necessary and sufficient for agreement throughout
$\Omega_\M$. We first illustrate the test, then state its conditions.

\begin{figure*}[t]
 \centering
 \begin{subfigure}[b]{.26\textwidth}
  \centering
  \vspace{0pt}
  \includegraphics[width=.88\linewidth]{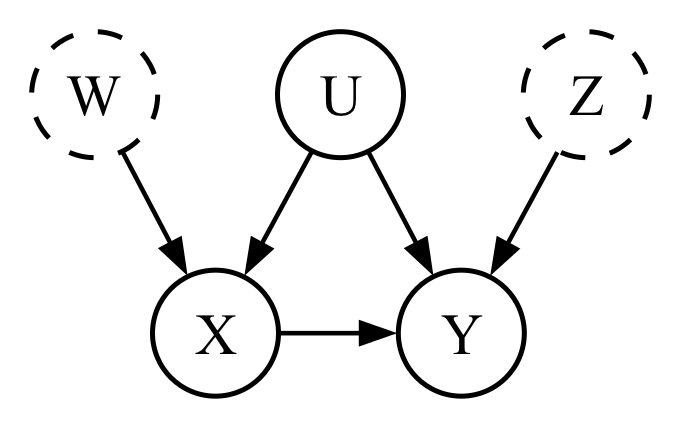}
  \vspace{1pt}

  {\footnotesize\setlength{\tabcolsep}{3pt}\renewcommand{\arraystretch}{1.0}
  \begin{tabular}{c|c}
   \toprule
   $Z$ & $\pr(Z)$\\\midrule
   $0$ & $1-\theta_1$\\
   $1$ & $\theta_1$\\\bottomrule
  \end{tabular}\quad
  \begin{tabular}{c|c}
   \toprule
   $W$ & $\pr(W)$\\\midrule
   $0$ & $1-\theta_2$\\
   $1$ & $\theta_2$\\\bottomrule
  \end{tabular}}
  \caption{BN and unknown CPTs.}
 \end{subfigure}\hfill
 \begin{subfigure}[b]{.27\textwidth}
  \centering
  \vspace{0pt}
  {\footnotesize\setlength{\tabcolsep}{3pt}\renewcommand{\arraystretch}{1.0}
  \begin{tabular}{cc|cc}
   \toprule
   \multicolumn{2}{c}{Parents} & \multicolumn{2}{c}{$\pr(X\mid U,W)$}\\
   $U$ & $W$ & $X=0$ & $X=1$\\\midrule
   $0$ & $0$ & $0.8$ & $0.2$\\
   $0$ & $1$ & $0.7$ & $0.3$\\
   $1$ & $0$ & $0.2$ & $0.8$\\
   $1$ & $1$ & $0.3$ & $0.7$\\\bottomrule
  \end{tabular}}
  \caption{Known CPT of $X$.}
 \end{subfigure}\hfill
 \begin{subfigure}[b]{.40\textwidth}
  \centering
  \vspace{0pt}
  {\footnotesize\renewcommand{\arraystretch}{1.05}
  \begin{tabular}{ccc|cc}
   \toprule
   \multicolumn{3}{c}{Parents}
    & \multicolumn{2}{c}{$\pr(Y\mid U,X,Z)$}\\
   \cmidrule(lr){1-3}\cmidrule(lr){4-5}
   $U$ & $X$ & $Z$ & $Y=0$ & $Y=1$\\
   \midrule
   $0$ & $0$ & $0$ & $0.4$ & $0.6$\\
   $0$ & $0$ & $1$ & $0.7$ & $0.3$\\
   $0$ & $1$ & $0$ & $0.8$ & $0.2$\\
   $0$ & $1$ & $1$ & $0.3$ & $0.7$\\
   \midrule
   $1$ & $0$ & $0$ & $0.9$ & $0.1$\\
   $1$ & $0$ & $1$ & $0.1$ & $0.9$\\
   $1$ & $1$ & $0$ & $0.2$ & $0.8$\\
   $1$ & $1$ & $1$ & $0.6$ & $0.4$\\
   \bottomrule
  \end{tabular}}
  \caption{Known CPT of $Y$.}
 \end{subfigure}
 \caption{BN and CPTs for $\argmax_u\pr(y\cond u)$. The unknown CPTs
 of $Z,W$ change the unit scores, but $u=1$ is always optimal.}
 \label{fig:boundary-two-pmfs}
\end{figure*}

\paragraph{Running example.}
In Figure~\ref{fig:boundary-two-pmfs}, the unknown CPTs of $Z,W$ are
parametrized by $\theta_\M=(\theta_1,\theta_2)\in[0,1]^2$.
We ask whether $\argmax_u\pr(y\mid u)$ is invariant over this space.

Neither $Z$ nor $W$ passes the d-separation test (Theorem~\ref{thm:dsep-rmap}),
because conditioning on the outcome $\E_1 = \{Y\}$ opens the paths
$Z\to Y\leftarrow U$ and $W\to X\to Y\leftarrow U$.
With $\E_2=\emptyset$, there is also no context for the CSI test
(Corollary~\ref{cor:csi-certificate}) to delete edges.
Thus the structural tests are inconclusive, but the known CPTs of $X,Y$
will certify the optimal unit.

For each unit $u\in\{0,1\}$, the score $\pr_{\theta_1,\theta_2}(y\mid u)$ is given by $\sum_{z,w,x}\pr_{\theta_1}(z)\pr_{\theta_2}(w)\pr(x\mid u,w)\pr(y\mid u,x,z)$.
Substituting the CPT values of $X$ and $Y$ gives
$\pr_{\theta_1,\theta_2}(y\mid u=0)=0.52-0.14\theta_1-0.04\theta_2+0.08\theta_1\theta_2$
and
$\pr_{\theta_1,\theta_2}(y\mid u=1)=0.66-0.16\theta_1-0.07\theta_2+0.12\theta_1\theta_2$.
Each score is \emph{multilinear}: it is affine in either parameter when
the other is fixed. Their difference is therefore multilinear as well,
and its value at any interior point is a convex combination of its values
at the four boundary points $(\theta_1,\theta_2)\in\{0,1\}^2$.

\begin{table}[t]
 \centering
 \caption{Unit scores at the four boundary parametrizations.}
 \label{tab:boundary-two-pmfs}
 \footnotesize
 \setlength{\tabcolsep}{3pt}
 \begin{tabular}{cc|cc}
  \toprule
  $\theta_1$ & $\theta_2$ & $\pr_{\theta_1,\theta_2}(y\mid U=0)$
  & $\pr_{\theta_1,\theta_2}(y\mid U=1)$\\
  \midrule
  $0$ & $0$ & $0.52$ & $0.66$\\
  $0$ & $1$ & $0.48$ & $0.59$\\
  $1$ & $0$ & $0.38$ & $0.50$\\
  $1$ & $1$ & $0.42$ & $0.55$\\
  \bottomrule
 \end{tabular}
 \label{tab:RMAP-boundaryexample}
\end{table}

Table~\ref{tab:boundary-two-pmfs} shows that $U=1$ is uniquely optimal
at all four vertices, hence throughout $[0,1]^2$ by multilinearity.
%  We can also verify this conclusion separately by computing the score difference:
% \[
% \pr_{\theta_1,\theta_2}(Y=1\mid U=1)
%  -\pr_{\theta_1,\theta_2}(Y=1\mid U=0)
%  =0.14-0.02\theta_1-0.03\theta_2+0.04\theta_1\theta_2>0.
% \].
Thus the missing CPTs affect the scores but not the optimal unit,
which is identifiable from $\theta_{X\mid UW}$ and $\theta_{Y\mid UXZ}$.

We now give general conditions under which the boundary test is exact.

% \paragraph{Relation to MAP.}
% For classical MAP, maximizing $\pr_\theta(\u\mid\e)$ is equivalent to
% maximizing $\pr_\theta(\u,\e)$, since the positive denominator
% $\pr_\theta(\e)$ is common to all candidates. This joint probability
% is multilinear in independently varying CPT rows, so the boundary test
% always applies on the product-simplex domain when the evidence has
% positive probability throughout. In contrast, an R-MAP score
% \[
%  \pr_\theta(\e_1\mid\u,\e_2)
%  =\frac{\pr_\theta(\e_1,\u,\e_2)}{\pr_\theta(\u,\e_2)}
% \]
% is generally a ratio of multilinear functions with a denominator that
% varies across candidates. Comparing two scores can therefore introduce
% squared parameter terms, and agreement at the vertices need not extend
% to the interior. Our example avoids this difficulty because the unknown
% CPTs affect neither $\pr(U=0)$ nor $\pr(U=1)$, leaving each score
% multilinear. The following theorem also covers cases where the
% denominators vary by a common positive factor.

% The next theorem gives graphical conditions under which this finite test
% is exact. Assume that $\U,\E_1,\E_2$ are pairwise disjoint, that
% $\U\cup\E_2\subseteq\K$, and that unknown CPT rows vary independently
% over their probability simplexes. We also require
% $\pr_{\theta_{\M}}(\u,\e_2)>0$ for every candidate unit and every
% parametrization.

\begin{theorem}[Boundary test]
\label{thm:boundary-check-rmap}
Consider a partially-specified BN $G$ where the CPTs $\theta_{\M}$
of some variables $\M$ are missing, and let $\pr_{\theta_{\M}}$ denote the
distribution induced by $G$ under a parametrization $\theta_{\M}\in\Omega_{\M}$.
Let $\VV(\Omega_\M)$ denote the set of \underline{boundary parametrizations} for $\theta_{\M}$.
For an R-MAP query $\argmax_{\u}\pr(\e_1\mid\u,\e_2)$,
suppose one of the following graphical conditions holds:
\begin{enumerate}
 \item $\U$ are roots and $\U\perp_G\E_2$.
 \item Every unknown-CPT variable $Z\in\M$ satisfies
 \[
 Z\notin\anc_G(\U\cup\E_2)
 \quad\text{or}\quad
 Z\perp_G\U\mid\E_2.
 \]
\end{enumerate}
If a unit $\u^*$ satisfies
$\u^*\in\argmax_{\u}\pr_{\theta_{\M}}(\e_1\mid\u,\e_2)$
for every $\theta_{\M}\in\VV(\Omega_{\M})$, then it also satisfies this relation
for every $\theta_{\M}\in\Omega_{\M}$.
Consequently, the optimal unit
$\u^*$ is identifiable without specifying the missing CPTs $\theta_{\M}$.
\end{theorem}
The reverse direction is immediate because
$\VV(\Omega_{\M})\subseteq\Omega_{\M}$.
The proof is given in Appendix~\ref{app:boundary-rmap-proof}.
In general, the score of a unit $\u$ in an R-MAP query is given by
{\em a ratio} of multilinear functions of the
missing parameters $\theta_{\M}$:
\[
 \pr_{\theta_{\M}}(\e_1\mid\u,\e_2)
 =\frac{\pr_{\theta_{\M}}(\e_1,\u,\e_2)}
        {\pr_{\theta_{\M}}(\u,\e_2)}
= \frac{N_\u(\theta_\M)}{D_\u(\theta_\M)}
 \label{eq:rmap-ratio-multilinear}
\]
Therefore, for general R-MAP queries, even if the optimal unit agrees for boundary parametrizations $\theta_{\M}\in\VV(\Omega_{\M})$, it
does not necessarily imply this unit will remain optimal for the whole parameter space $\theta_{\M}\in \Omega_{\M}$.
\footnote{For classical MAP $\argmax_\u \pr(\u\mid\e)$, maximizing
$\pr(\u\mid\e)$ is equivalent to maximizing the marginal
$\pr(\u,\e)$, which is multilinear. Therefore,
agreement at all boundary parametrizations is always necessary and sufficient
for optimal-unit identifiability in classical MAP.}
Theorem~\ref{thm:boundary-check-rmap} characterizes conditions under
which R-MAP reduces to comparing multilinear functions.
The example satisfies both: $U$ is a root, $\E_2=\emptyset$, and neither
$Z$ nor $W$ is an ancestor of $U$. Thus $(\theta_1,\theta_2)$ are absent
from the denominator $\pr(u)$, explaining its multilinear scores.

\subsection{Lifting the Boundary Test to Causal Unit Selection}
\label{sec:boundary-unit-selection}

The reduction in Section~\ref{sec:technical-background} allows us to apply the
boundary test to a causal objective $L$ with a PSCM $G$, 
under the constraint that the missing PMF of a variable
must remain {\em tied} on the objective model $G^\obj$.
For each non-unit variable $Z\in\M$, its copies
$Z^{(1)},\ldots,Z^{(n)}$ in $G^\obj$ must all use the same PMF $\theta_Z$.
Thus, each boundary parametrization $\theta_\M\in\VV(\Omega_\M)$ of the
original SCM induces a {\em consistent boundary parametrization} of
$G^\obj$: every copy of $Z$ receives $\theta_Z$.
When running the boundary test on $G^\obj$, we test only these consistent parametrizations.
The following result gives graphical conditions under which this test is
sufficient and necessary, assuming all components in $L$ share the same evidence
instantiation $\o$, including the case of no evidence.

\begin{theorem}[Boundary test for unit selection]
\label{thm:boundary-unit-selection}
Consider a partially-specified SCM $G$ where all endogenous functions are known,
but some exogenous variables $\M$ have unknown PMFs $\theta_\M$ which vary over $\Omega_\M$.
Consider a causal objective function $L(\u)$ in Equation~\ref{eq:causal-objective-class}
where all components have the same evidence instantiation $\o$.
Let $\M_{test} = \M \setminus (\U \cup \O)$.\footnote{
If an unknown-PMF root $Z$ is also a unit variable or an evidence variable, $Z \in \M\cap(\U\cup\O)$,
then its PMF is value-irrelevant to the objective function $L$ by
Proposition~\ref{prop:root-unit-value-irrelevance} in Appendix~\ref{app:value-irrelevance-proofs}.
We may assign any PMF for $Z$ and omit it from the enumeration parameter space $\Omega_\M$.
}

Suppose every unknown-PMF variable $Z \in \M_{test}$ satisfies
\begin{equation}
 Z\notin\anc_G(\U\cup\O)
 \quad\text{or}\quad
 Z\perp_G\U\mid\O.
 \label{eq:boundary-causal-graph}
\end{equation}

If a unit $\u^*$ maximizes $L_{\theta_{\M}}(\u)$ at every
$\theta_\M\in\VV(\Omega_\M)$, then it maximizes $L_{\theta_\M}(\u)$ at every
$\theta_\M\in\Omega_\M$.
Consequently, the optimal unit
$\u^*$ of objective $L$ is identifiable without specifying the missing PMFs $\theta_{\M}$.

% Consider a PSCM $G$ with known internal structural functions and mutually
% independent exogenous roots. Let $\M$ be the roots with unknown PMFs, disjoint
% from $\U\cup\E$, and let their PMFs vary independently over $\Omega_\M$.
% Consider an objective $L_{\theta_\M}(\u)$, with fixed real coefficients, in
% Equation~\ref{eq:causal-objective-class} whose additive components all have
% the same factual evidence $\e$. Assume
% $\pr_{\theta_\M}(\u,\e)>0$ for every candidate unit and every
% $\theta_\M\in\Omega_\M$. Suppose every $Z\in\M$ satisfies
% \begin{equation}
%  Z\notin\anc_G(\U\cup\E)
%  \quad\text{or}\quad
%  Z\perp_G\U\mid\E.
%  \label{eq:boundary-causal-graph}
% \end{equation}
% If a unit $\u^*$ maximizes $L_{\theta_\M}(\u)$ at every
% $\theta_\M\in\VV(\Omega_\M)$, then it maximizes the objective at every
% $\theta_\M\in\Omega_\M$. In particular, $\u^*$ is uniquely optimal
% throughout $\Omega_\M$ if and only if the same $\u^*$ is uniquely optimal
% at every boundary parametrization.
\end{theorem}

The proof is in Appendix~\ref{app:boundary-causal-proof}.
We also give in Appendix~\ref{app:boundary-causal-limits} counterexamples showing why
the assumption of shared evidence instantiation for $L$ is needed and why independently testing
all copies of a missing-PMF variable is sufficient but not necessary.

A common case follows immediately.

\begin{corollary}[Root units without evidence]
\label{cor:boundary-causal-special}
Under the assumptions of Theorem~\ref{thm:boundary-unit-selection},
if the unit variables $\U$ are roots and $L$ has no evidence, then the
boundary test is necessary and sufficient for optimal-unit identifiability.
This includes the benefit function of~\citet{LiPearl2019} with root units.
\end{corollary}

To illustrate, consider the benefit-function example of Figure~\ref{fig:parametric-causal}.
Suppose the PMF of root $Z$ in (a) is missing, with $\theta=\pr(Z=1)$.
Its two copies $Z^1$ and $Z^2$ in the objective model (b) share $\theta$, so the test checks only the
tied endpoints $(0,0)$ and $(1,1)$; if both select the same optimal unit, then
Corollary~\ref{cor:boundary-causal-special} certifies its identifiability; for the full calculation of this example, see Appendix~\ref{app:boundary-benefit-example}.

\paragraph{Algorithm}
These results give a two-stage optimal-unit identifiability algorithm for Definition~\ref{def:unit-select-id-problem}. First, use the certificates in Section~\ref{sec:structural-irrelevance} to remove missing PMFs $\Theta_\A \subseteq \Theta_\M$ that are argmax-irrelevant to the optimal unit, and fix them arbitrarily. Second, enumerate the boundary parametrizations of the remaining PMFs $\theta_\B = \theta_\M \setminus \theta_\A$, run \texttt{RMAP\_VE} on the corresponding objective model and check whether the resulting argmax sets have a common unit $\u^*$. If so, then the optimal unit is identifiable and it is $\u^*$; otherwise, it is not uniquely identifiable.
% If the PSCM $G$ and $L(\u)$ satisfy the graphical condition in Theorem~\ref{thm:boundary-unit-selection}, this algorithm is sufficient and necessary. 
For $b$ boundary parametrizations, an objective model with $N$ variables of at most $d$ states, and a $\U$-constrained elimination width $w$, the second stage takes $O(bN d^{w+1})$ time. The algorithm and its full analysis are in Appendix~\ref{app:two-stage-algorithm}.

\section{Conclusion}
\label{sec:conclusion}

In this paper, we studied causal unit selection when the causal structure is available but PMFs of exogenous variables are missing. This setting relaxes the fully specified model assumption used in prior work for exact optimization.
We introduced the problem of optimal-unit identifiability, which asks whether the optimal unit of a causal objective function can be uniquely determined by known parameters in an SCM.
The key insight is that a missing parameter may change the value of the objective function for some units, but leave the maximizing unit unchanged.
We formalized this notion using argmax-irrelevance of parameters, and developed several sufficient conditions for certifying such parameters, based on causal graph and CSI constraint.
We finally provide a parametric test that is sufficient and necessary for optimal-unit identifiability under our settings, by testing whether the same optimal unit is obtained at all boundary parametrizations.

\subsection*{AI Use Statement}

We used generative AI tools to assist with proof development, editing and formatting the manuscript. 
The authors conceived the research questions, discovered and developed the main results, and prepared the first draft of this paper independently. 
We have reviewed and checked all theorems, claims, and AI-assisted proofs, and take full responsibility for their correctness and the final content of this work.

\subsection*{Ethics Statement}

This paper is theoretical and does not involve human subjects or empirical data.

\subsection*{Reproducibility Statement}

This paper is theoretical; proofs of the main results are provided in the appendix.

\bibliographystyle{plainnat}
\bibliography{references,bib/reference,bib/references,bib/references2,bib/refs}

@inproceedings{ijcai/AvinSP05,
  author    = {Chen Avin and
               Ilya Shpitser and
               Judea Pearl},
  title     = {Identifiability of Path-Specific Effects},
  booktitle = {{IJCAI}},
  pages     = {357--363},
  publisher = {Professional Book Center},
  year      = {2005}
}

@inproceedings{aaai/BalkeP94,
  author    = {Alexander Balke and
               Judea Pearl},
  title     = {Probabilistic Evaluation of Counterfactual Queries},
  booktitle = {{AAAI}},
  pages     = {230--237},
  publisher = {{AAAI} Press / The {MIT} Press},
  year      = {1994}
}

@book{pearl16b,
  title={Causal inference in statistics: A primer},
  author={Pearl, Judea and Glymour, Madelyn and Jewell, Nicholas P},
  year={2016},
  publisher={John Wiley \& Sons}
}

@book{pearl00b,
key = "pearl00b",
author = "Judea Pearl",
title = "Causality: Models, Reasoning, and Inference",
year = "2000",
publisher = "Cambridge University Press"
}

@book{pearlBNbook,
  author    = {Judea Pearl},
  title     = {Probabilistic Reasoning in Intelligent Systems: Networks of Plausible
               Inference},
  series    = {Morgan Kaufmann Series in Representation and Reasoning},
  publisher = {Morgan Kaufmann},
  year      = {1989}
}

@book{DarwicheBook09,
  author    = {Adnan Darwiche},
  title     = {Modeling and Reasoning with Bayesian Networks},
  publisher = {Cambridge University Press},
  year      = {2009}
}

@misc{ChenDarwiche2026Granularity,
  author = {Yizuo Chen and Adnan Darwiche},
  title = {On the Granularity of Causal Effect Identifiability},
  year = {2026},
  eprint = {2510.16703},
  archivePrefix = {arXiv},
  primaryClass = {cs.LG},
  note = {Version 3, July 22, 2026},
  url = {https://arxiv.org/abs/2510.16703}
}

@inproceedings{Boutilier1996CSI,
  author = {Craig Boutilier and Nir Friedman and Moises Goldszmidt and Daphne Koller},
  title = {Context-Specific Independence in Bayesian Networks},
  booktitle = {Proceedings of the Twelfth Conference on Uncertainty in Artificial Intelligence},
  pages = {115--123},
  publisher = {Morgan Kaufmann},
  year = {1996}
}

@inproceedings{HuangDarwiche2023UnitSelection,
  author = {Haiying Huang and Adnan Darwiche},
  title = {An Algorithm and Complexity Results for Causal Unit Selection},
  booktitle = {Proceedings of the Second Conference on Causal Learning and Reasoning},
  series = {Proceedings of Machine Learning Research},
  volume = {213},
  pages = {1--26},
  publisher = {PMLR},
  year = {2023},
  url = {https://proceedings.mlr.press/v213/huang23a.html}
}

@inproceedings{LiPearl2019,
  author = {Ang Li and Judea Pearl},
  title = {Unit Selection Based on Counterfactual Logic},
  booktitle = {Proceedings of the Twenty-Eighth International Joint Conference on Artificial Intelligence},
  pages = {1793--1799},
  year = {2019},
  doi = {10.24963/ijcai.2019/248},
  url = {https://www.ijcai.org/proceedings/2019/248}
}

@article{LiPearl2022CausalDiagram,
  author = {Ang Li and Judea Pearl},
  title = {Unit Selection with Causal Diagram},
  journal = {Proceedings of the AAAI Conference on Artificial Intelligence},
  volume = {36},
  number = {5},
  pages = {5765--5772},
  year = {2022},
  doi = {10.1609/aaai.v36i5.20519}
}

@inproceedings{LiPearl2023ObservationalData,
  author = {Ang Li and Judea Pearl},
  title = {Probabilities of Causation: Role of Observational Data},
  booktitle = {Proceedings of the 26th International Conference on Artificial Intelligence and Statistics},
  series = {Proceedings of Machine Learning Research},
  volume = {206},
  pages = {10012--10027},
  year = {2023},
  publisher = {PMLR},
  url = {https://proceedings.mlr.press/v206/li23d.html}
}

@article{LiPearl2024Nonbinary,
  author = {Ang Li and Judea Pearl},
  title = {Unit Selection with Nonbinary Treatment and Effect},
  journal = {Proceedings of the AAAI Conference on Artificial Intelligence},
  volume = {38},
  number = {18},
  pages = {20473--20480},
  year = {2024},
  doi = {10.1609/aaai.v38i18.30031}
}

@misc{LiEtAl2022FinitePopulation,
  author = {Ang Li and Song Jiang and Yizhou Sun and Judea Pearl},
  title = {Unit Selection: Learning Benefit Function from Finite Population Data},
  year = {2022},
  note = {NeurIPS Workshop on Causality for Real-world Impact},
  url = {https://arxiv.org/abs/2210.08203}
}

@inproceedings{LiEtAl2026EpsilonIdentifiability,
  author = {Ang Li and Scott Mueller and Xin Shu and Judea Pearl},
  title = {$\epsilon$-Identifiability of Causal Quantities},
  booktitle = {Proceedings of the 29th International Conference on Artificial Intelligence and Statistics},
  series = {Proceedings of Machine Learning Research},
  volume = {300},
  pages = {4978--4986},
  year = {2026},
  publisher = {PMLR},
  url = {https://proceedings.mlr.press/v300/li26j.html}
}

@inproceedings{HuangDarwiche2024Circuits,
  author = {Haiying Huang and Adnan Darwiche},
  title = {Causal Unit Selection using Tractable Arithmetic Circuits},
  booktitle = {The International FLAIRS Conference Proceedings},
  volume = {37},
  year = {2024},
  doi = {10.32473/flairs.37.1.135607},
  url = {https://journals.flvc.org/FLAIRS/article/view/135607}
}

@article{HuangDarwiche2026Algorithmic,
  author = {Haiying Huang and Adnan Darwiche},
  title = {An Algorithmic Treatment of Causal Unit Selection},
  journal = {Entropy},
  volume = {28},
  number = {5},
  pages = {515},
  year = {2026},
  doi = {10.3390/e28050515},
  url = {https://www.mdpi.com/1099-4300/28/5/515}
}

@article{ZaffalonEtAl2024CounterfactualBounds,
  author = {Marco Zaffalon and Alessandro Antonucci and Rafael Caba{\~n}as and David Huber and Dario Azzimonti},
  title = {Efficient Computation of Counterfactual Bounds},
  journal = {International Journal of Approximate Reasoning},
  volume = {171},
  pages = {109111},
  year = {2024},
  doi = {10.1016/j.ijar.2023.109111},
  url = {https://doi.org/10.1016/j.ijar.2023.109111}
}

@inproceedings{HuberEtAl2023TractableBounding,
  author = {David Huber and Yizuo Chen and Alessandro Antonucci and Adnan Darwiche and Marco Zaffalon},
  title = {Tractable Bounding of Counterfactual Queries by Knowledge Compilation},
  booktitle = {Proceedings of the 6th Workshop on Tractable Probabilistic Modeling at UAI},
  year = {2023},
  url = {https://arxiv.org/abs/2310.03352}
}

@article{tikka2019identifying,
  title={Identifying causal effects via context-specific independence relations},
  author={Tikka, Santtu and Hyttinen, Antti and Karvanen, Juha},
  journal={Advances in neural information processing systems},
  volume={32},
  year={2019}
}

@article{ScholkopfEtAl2021CausalRepresentation,
  author = {Bernhard Sch{"o}lkopf and Francesco Locatello and Stefan Bauer and Nan Rosemary Ke and Nal Kalchbrenner and Anirudh Goyal and Yoshua Bengio},
  title = {Toward Causal Representation Learning},
  journal = {Proceedings of the IEEE},
  volume = {109},
  number = {5},
  pages = {612--634},
  year = {2021},
  doi = {10.1109/JPROC.2021.3058954}
}

@article{SachsEtAl2005Protein,
  author = {Karen Sachs and Omar Perez and Dana Pe'er and Douglas A. Lauffenburger and Garry P. Nolan},
  title = {Causal Protein-Signaling Networks Derived from Multiparameter Single-Cell Data},
  journal = {Science},
  volume = {308},
  number = {5721},
  pages = {523--529},
  year = {2005},
  doi = {10.1126/science.1105809}
}

@article{RzepakowskiJaroszewicz2012Uplift,
  author = {Piotr Rzepakowski and Szymon Jaroszewicz},
  title = {Decision Trees for Uplift Modeling with Single and Multiple Treatments},
  journal = {Knowledge and Information Systems},
  volume = {32},
  pages = {303--327},
  year = {2012},
  doi = {10.1007/s10115-011-0434-0}
}

@inproceedings{AhmedEtAl2021CausalWorld,
  author = {Ossama Ahmed and Frederik Tr{"a}uble and Anirudh Goyal and Alexander Neitz and Yoshua Bengio and Bernhard Sch{"o}lkopf and Manuel W{"u}thrich and Stefan Bauer},
  title = {{CausalWorld}: A Robotic Manipulation Benchmark for Causal Structure and Transfer Learning},
  booktitle = {International Conference on Learning Representations},
  year = {2021},
  url = {https://openreview.net/forum?id=SK7A5pdrgov}
}

@inproceedings{SchnabelEtAl2016Recommendations,
  author = {Tobias Schnabel and Adith Swaminathan and Ashudeep Singh and Navin Chandak and Thorsten Joachims},
  title = {Recommendations as Treatments: Debiasing Learning and Evaluation},
  booktitle = {Proceedings of the 33rd International Conference on Machine Learning},
  series = {Proceedings of Machine Learning Research},
  volume = {48},
  pages = {1670--1679},
  year = {2016},
  publisher = {PMLR},
  url = {https://proceedings.mlr.press/v48/schnabel16.html}
}

\clearpage
\appendix
\onecolumn
\thispagestyle{empty}
\preprinttitle{Supplementary Materials}
\section{Proofs}
\subsection{Proof of Theorem~\ref{thm:dsep-rmap}}
\label{app:dsep-certificate-proof}
We show that when the conditions in Theorem~\ref{thm:dsep-rmap} hold, the
constant \(c\) is given by
\begin{equation}
    c=\frac{\wt{\pr}(\e_1\cond\e_2)}{\pr(\e_1\cond\e_2)},
    \label{eq:dsep-scaling-constant}
\end{equation}
which is independent of the unit \(\u\).

Let \(\theta_{z\mid\p}\) and \(\wt\theta_{z\mid\p}\) denote two
corresponding CPT values for \(Z\) in \(\pr\) and \(\wt\pr\), respectively.
Define the local likelihood ratio
\begin{equation}
    \lambda_Z(z,\p)
    =\frac{\wt\theta_{z\mid\p}}{\theta_{z\mid\p}},
    \label{eq:local-likelihood-ratio}
\end{equation}
which ranges over
\[
    z\in\operatorname{Val}(Z)
    \quad\text{and}\quad
    \p\in\operatorname{Val}(\P).
\]

For every complete instantiation \(\x\) of the network, let \(z\) and \(\p\)
denote the values of \(Z\) and its parents consistent with \(\x\), denoted
\(z,\p\sim\x\). The two BN factorizations give
\[
    \pr(\x)
    =\theta_{z\mid\p}
    \prod_{Y\ne Z}\theta_{y\mid\pa_Y}
\]
and
\[
    \wt\pr(\x)
    =\wt\theta_{z\mid\p}
    \prod_{Y\ne Z}\theta_{y\mid\pa_Y}.
\]
All factors except the one associated with \(Z\) cancel. Therefore,
\begin{equation}
    \wt\pr(\x)
    =\pr(\x)\lambda_Z(z,\p)
    =\pr(\x)\frac{\wt\theta_{z\mid\p}}{\theta_{z\mid\p}},
    \qquad z,\p\sim\x.
    \label{eq:complete-instantiation-scaling}
\end{equation}
Equation~\ref{eq:complete-instantiation-scaling} describes how the probability
of each complete instantiation changes with the CPT of \(Z\). To apply it to
the R-MAP score, we first establish a lemma that shows how a marginal
probability of the form \(\pr(\u,\c)\) changes with the CPT of \(Z\).

\begin{lemma}[Marginal scaling under a CPT change]
\label{lem:marginal-scaling}
Suppose \(\C\), \(\U\), and \(\{Z\}\) are disjoint sets of variables in
\(G\), and let \(\c\) be an instantiation of \(\C\) such that
\(\pr(\c)>0\). If
\[
    Z\perp_G\U\cond\C,
\]
then there is a constant \(k(\c)>0\), independent of \(\u\), such that for
every instantiation \(\u\),
\begin{equation}
    \wt\pr(\u,\c)=k(\c)\pr(\u,\c).
    \label{eq:marginal-scaling}
\end{equation}
\end{lemma}

\begin{proof}
We show that when the condition in Lemma~\ref{lem:marginal-scaling} holds, the
constant \(k(\c)\) is given by
\begin{equation}
    k(\c)=\frac{\wt\pr(\c)}{\pr(\c)}.
    \label{eq:marginal-scaling-constant}
\end{equation}

Let \(\P\) be the parents of \(Z\), and let \(\X\) denote all variables in
the network. We consider two cases.

\paragraph{Case 1: \(\P\cap\C=\varnothing\).}
In this case, none of \(Z\)'s parents is fixed by the context \(\C=\c\). We
first note that
\begin{equation}
    Z\perp_G\U\cond\C
    \quad\Longrightarrow\quad
    \{Z\}\cup\P\perp_G\U\cond\C,
    \label{eq:family-dsep-case1}
\end{equation}
which can be proved by contraposition. Therefore, the d-separation condition
implies
\[
    \pr(z,\p\cond\u,\c)=\pr(z,\p\cond\c).
\]

Let
\[
    \V=\X\setminus
    \bigl(\U\cup\C\cup\{Z\}\cup\P\bigr)
\]
denote the remaining variables in \(G\). We have
\begin{align}
\wt\pr(\u,\c)
&=\sum_{\v,z,\p}\wt\pr(\u,\v,z,\p,\c) \notag\\
&=\sum_{\v,z,\p}
  \frac{\wt\theta_{z\mid\p}}{\theta_{z\mid\p}}
  \pr(\u,\v,z,\p,\c)
  &&\text{by Equation~\ref{eq:complete-instantiation-scaling}} \notag\\
&=\sum_{z,\p}
  \frac{\wt\theta_{z\mid\p}}{\theta_{z\mid\p}}
  \sum_{\v}\pr(\u,\v,z,\p,\c) \notag\\
&=\sum_{z,\p}
  \frac{\wt\theta_{z\mid\p}}{\theta_{z\mid\p}}
  \pr(\u,z,\p,\c) \notag\\
&=\pr(\u,\c)
  \sum_{z,\p}
  \frac{\wt\theta_{z\mid\p}}{\theta_{z\mid\p}}
  \pr(z,\p\cond\u,\c) \notag\\
&=\pr(\u,\c)
  \sum_{z,\p}
  \frac{\wt\theta_{z\mid\p}}{\theta_{z\mid\p}}
  \pr(z,\p\cond\c)
  &&\text{by Equation~\ref{eq:family-dsep-case1}} \notag\\
&=\pr(\u,\c)
  \underbrace{\left[
  \sum_{z,\p}
  \frac{\wt\theta_{z\mid\p}}{\theta_{z\mid\p}}
  \pr(z,\p\cond\c)
  \right]}_{k(\c)} \notag\\
&=k(\c)\pr(\u,\c).
\label{eq:marginal-scaling-case1}
\end{align}
The constant \(k(\c)\) depends only on the context \(\c\) and is independent
of the unit \(\u\).

\paragraph{Case 2: \(\P\cap\C\ne\varnothing\).}
We now consider the more general case in which some parents of \(Z\) may be
fixed by the context \(\C=\c\), while the others are not. Partition the
parents \(\P\) into
\[
    \P_C=\P\cap\C,
    \qquad
    \P_{-C}=\P\setminus\C.
\]
As in Case 1, the d-separation condition implies
\begin{equation}
    Z\perp_G\U\cond\C
    \quad\Longrightarrow\quad
    \{Z\}\cup\P_{-C}\perp_G\U\cond\C.
    \label{eq:family-dsep-case2}
\end{equation}
Therefore,
\[
    \pr(z,\p_{-C}\cond\u,\c)
    =\pr(z,\p_{-C}\cond\c).
\]

Let
\[
    \V=\X\setminus
    \bigl(\U\cup\C\cup\{Z\}\cup\P_{-C}\bigr)
\]
denote the remaining variables in \(G\). Since \(\p_C\) is fixed by
\(\c\), the full parent instantiation is
\(\p=(\p_{-C},\p_C)\). We then have
\begin{align}
\wt\pr(\u,\c)
&=\sum_{\v,z,\p_{-C}}
  \wt\pr(\u,\v,z,\p_{-C},\c) \notag\\
&=\sum_{\v,z,\p_{-C}}
  \frac{\wt\theta_{z\mid\p_{-C},\p_C}}
       {\theta_{z\mid\p_{-C},\p_C}}
  \pr(\u,\v,z,\p_{-C},\c)
  &&\text{by Equation~\ref{eq:complete-instantiation-scaling}} \notag\\
&=\sum_{z,\p_{-C}}
  \frac{\wt\theta_{z\mid\p_{-C},\p_C}}
       {\theta_{z\mid\p_{-C},\p_C}}
  \sum_{\v}\pr(\u,\v,z,\p_{-C},\c) \notag\\
&=\sum_{z,\p_{-C}}
  \frac{\wt\theta_{z\mid\p_{-C},\p_C}}
       {\theta_{z\mid\p_{-C},\p_C}}
  \pr(\u,z,\p_{-C},\c) \notag\\
&=\pr(\u,\c)
  \sum_{z,\p_{-C}}
  \frac{\wt\theta_{z\mid\p_{-C},\p_C}}
       {\theta_{z\mid\p_{-C},\p_C}}
  \pr(z,\p_{-C}\cond\u,\c) \notag\\
&=\pr(\u,\c)
  \sum_{z,\p_{-C}}
  \frac{\wt\theta_{z\mid\p_{-C},\p_C}}
       {\theta_{z\mid\p_{-C},\p_C}}
  \pr(z,\p_{-C}\cond\c)
  &&\text{by Equation~\ref{eq:family-dsep-case2}} \notag\\
&=\pr(\u,\c)
  \underbrace{\left[
  \sum_{z,\p_{-C}}
  \frac{\wt\theta_{z\mid\p_{-C},\p_C}}
       {\theta_{z\mid\p_{-C},\p_C}}
  \pr(z,\p_{-C}\cond\c)
  \right]}_{k(\c)} \notag\\
&=k(\c)\pr(\u,\c).
\label{eq:marginal-scaling-case2}
\end{align}

In both cases, \(k(\c)\) is independent of \(\u\) and strictly positive.
Summing over \(\u\) also gives
\[
    k(\c)
    =\frac{\sum_{\u}\wt\pr(\u,\c)}
           {\sum_{\u}\pr(\u,\c)}
    =\frac{\wt\pr(\c)}{\pr(\c)}.
\]
This completes the proof of Lemma~\ref{lem:marginal-scaling}.
\end{proof}

We are now ready to finish the proof of Theorem~\ref{thm:dsep-rmap} based on
Lemma~\ref{lem:marginal-scaling}. The unit score is given by a ratio of two
marginal probabilities:
\begin{equation}
    \pr(\e_1\cond\u,\e_2)
    =\frac{\pr(\u,\e_1,\e_2)}{\pr(\u,\e_2)}.
    \label{eq:rmap-score-ratio}
\end{equation}
Apply Lemma~\ref{lem:marginal-scaling} with
\(\C=\E_1\cup\E_2\). The first d-separation condition in
Theorem~\ref{thm:dsep-rmap} implies that there is a constant \(k_1>0\),
independent of \(\u\), such that
\[
    \wt\pr(\u,\e_1,\e_2)
    =k_1\pr(\u,\e_1,\e_2),
\]
where
\[
    k_1=\frac{\wt\pr(\e_1,\e_2)}{\pr(\e_1,\e_2)}.
\]
Apply Lemma~\ref{lem:marginal-scaling} again with \(\C=\E_2\). The second
d-separation condition implies that there is a constant \(k_2>0\), independent
of \(\u\), such that
\[
    \wt\pr(\u,\e_2)=k_2\pr(\u,\e_2),
\]
where
\[
    k_2=\frac{\wt\pr(\e_2)}{\pr(\e_2)}.
\]
Hence,
\begin{align*}
\wt\pr(\e_1\cond\u,\e_2)
&=\frac{\wt\pr(\u,\e_1,\e_2)}
        {\wt\pr(\u,\e_2)}\\
&=\frac{k_1}{k_2}
  \frac{\pr(\u,\e_1,\e_2)}{\pr(\u,\e_2)}\\
&=\frac{k_1}{k_2}\pr(\e_1\cond\u,\e_2).
\end{align*}
The constant \(c\) is positive and does not depend on \(\u\). It is given by
\[
    c=\frac{k_1}{k_2}
    =\frac{
        \wt\pr(\e_1,\e_2)/\pr(\e_1,\e_2)
      }{
        \wt\pr(\e_2)/\pr(\e_2)
      }
    =\frac{\wt\pr(\e_1\cond\e_2)}
           {\pr(\e_1\cond\e_2)}.
\]
Multiplying every unit score by the same positive constant preserves the
argmax. Thus,
\[
    \argmax_{\u}\wt\pr(\e_1\cond\u,\e_2)
    =\argmax_{\u}\pr(\e_1\cond\u,\e_2).
\]
This completes the proof.

\subsection{Proof of Theorem~\ref{thm:lifted-dsep}}
\label{app:lifted-dsep-proof}
In the objective model, change the CPTs of
\(Z^{(1)},\ldots,Z^{(n)}\) one at a time. By
Theorem~\ref{thm:dsep-rmap}, changing the CPT of \(Z^{(i)}\) multiplies every
R-MAP score by a positive constant \(c_i\) that is independent of \(\u\).
Therefore,
\[
\pr_{\wt{\theta}}^\obj(\e_1\cond\u,\e_2)
=
\left(\prod_{i=1}^{n}c_i\right)
\pr_\theta^\obj(\e_1\cond\u,\e_2).
\]
The objective-model reduction in Section~\ref{sec:lifted-dsep-certificate} then gives
the common-scaling relation in Theorem~\ref{thm:lifted-dsep} with
\(c=\prod_{i=1}^{n}c_i\). Since \(c\) is positive and independent of
\(\u\), the maximizing units are unchanged.

The intermediate objective models in this argument may assign different PMFs
to different copies of \(Z\), and therefore need not correspond to valid SCM
parametrizations. They are used only to apply Theorem~\ref{thm:dsep-rmap} to
one CPT at a time in the ordinary BN parameter space. The first and last
objective models correspond to the two valid SCM parametrizations being
compared.

\subsection{An Example of Theorem~\ref{thm:lifted-dsep}}
\label{app:lifted-dsep-example}
\begin{figure}[htbp]
    \centering
    \begin{subfigure}[t]{.31\textwidth}
        \centering
        \includegraphics[width=.94\linewidth]{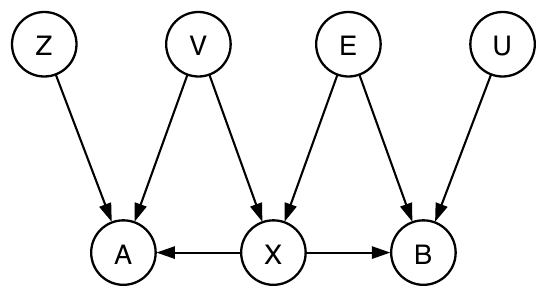}
        \caption{Original causal graph \(G\).}
    \end{subfigure}
    \hfill
    \begin{subfigure}[t]{.55\textwidth}
        \centering
        \includegraphics[width=.94\linewidth]{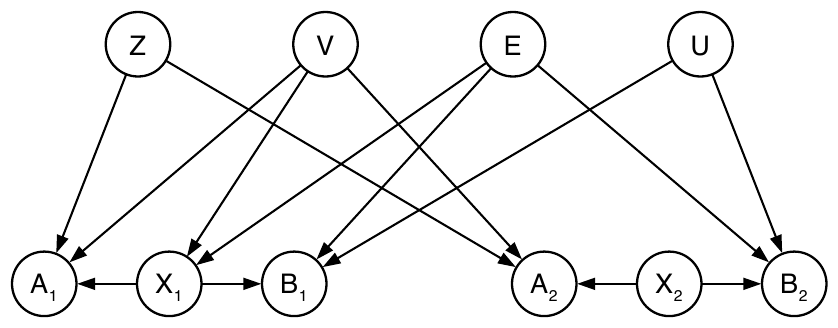}
        \caption{Objective graph \(G^\obj\).}
    \end{subfigure}
    \caption{A counterfactual unit-selection problem in which changing the PMF
    of \(Z\) may change every unit score but cannot change the
    optimal unit in this example.
    In (b), subscript $1$ denotes the factual world and subscript $2$
    denotes the intervention world, respectively.}
    \label{fig:counterfactual-lift}
\end{figure}

\paragraph{Example.}
Consider the causal graph in Figure~\ref{fig:counterfactual-lift}(a) where
\(U\) is the unit, \(X\) is the treatment, and \(A\) and \(B\) are two outcomes.
Exogenous variable \(Z\) has an unknown PMF,
and exogenous variable \(E\) is observed.
Consider the causal objective
\(\argmax_u\pr(a_x,b_x\cond a',b',x',e,u)\).
This query selects the unit \(u\) that maximizes the probability that both
outcomes change from \((a',b')\) under \(x'\) to \((a,b)\) under \(x\), given evidence \(e\).
The reduction gives the objective model in Figure~\ref{fig:counterfactual-lift}(b)
and the equivalent R-MAP query
\(
 \argmax_u\pr^\obj(a_2,b_2\mid a'_1,b'_1,x'_1,x_2,e,u).
\)
Taking
\(\E_1=\{A_2,B_2\}\) and
\(\E_2=\{A_1,B_1,X_1,X_2,E\}\), 
the conditions in Theorem~\ref{thm:lifted-dsep} are satisfied on the objective model $G^\obj$.
Therefore, changing the PMF of
\(Z\) cannot change the optimal unit in this example,
even though it may change the
counterfactual score for every unit.

% \subsection{Single-counterfactual d-separation argument}
% \label{app:single-counterfactual-dsep-proof}
% \input{sections/appendix_single_counterfactual_dsep}

\subsection{Proof of Corollary~\ref{cor:csi-certificate}}
\label{app:csi-certificate-proof}
Fix the query context \(\s=\e_2\) from Corollary~\ref{cor:csi-certificate}.
The local CSI constraints hold for the corresponding world copies and remain
valid when their exogenous root PMFs change. By the soundness of
CSI-separation~\citep[Theorem~2.4]{Boutilier1996CSI}, the d-separations
required by the corollary imply the corresponding conditional
independencies in the original objective-model distribution under \(\e_2\).
We use these independencies directly, without assigning CPTs to the CI-graph.

Change the PMFs of \(Z^{(1)},\ldots,Z^{(n)}\) one at a time.
At step \(i\), let \(P\) and \(Q\) denote the objective-model distributions
before and after changing the PMF of \(Z^{(i)}\) from \(\theta_Z\) to
\(\wt{\theta}_Z\), with all other CPTs fixed. Define
\[
 \lambda_i(z)=\frac{\wt{\theta}_Z(z)}{\theta_Z(z)}.
\]
On the common support, the original BN factorization gives
\[
 Q(\mathbf v)=\lambda_i(z)P(\mathbf v),
 \qquad z\text{ is the value of }Z^{(i)}\text{ in }\mathbf v.
\]
For either event \(\mathbf f=\e_2\) or \(\mathbf f=(\e_1,\e_2)\), CSI-separation implies
\(Z^{(i)}\perp\U\mid\mathbf f\). Hence, whenever \(P(\u,\mathbf f)>0\),
\begin{align*}
 Q(\u,\mathbf f)
 &=P(\u,\mathbf f)\sum_z\lambda_i(z)P(z\mid\u,\mathbf f)\\
 &=P(\u,\mathbf f)\underbrace{\sum_z\lambda_i(z)P(z\mid\mathbf f)}_{k_i(\mathbf f)}.
\end{align*}
The multiplier \(k_i(\mathbf f)>0\) is independent of \(\u\).
If \(P(\u,\mathbf f)=0\), common support gives \(Q(\u,\mathbf f)=0\), so the same
scaling identity holds for that unit as well. If the numerator event has
zero probability for every unit, it remains impossible throughout the PMF
changes and all units tie. Otherwise,
\[
 Q(\e_1\mid\u,\e_2)
 =\frac{k_i(\e_1,\e_2)}{k_i(\e_2)}
  P(\e_1\mid\u,\e_2).
\]
Thus each step multiplies every unit score by a common positive constant.
The local CSIs continue to hold in every intermediate model, since only
root PMFs change and the constrained mechanisms remain fixed. Repeating
this argument for all copies preserves the R-MAP argmax and therefore the
maximizing units of the original causal objective.

\subsection{Value-Irrelevance Certificates and Proofs}
\label{app:value-irrelevance-proofs}
The following two standard cases establish value irrelevance directly.
We write \(\anc_G(\V)\) for the ancestors of variables \(\V\) in \(G\).

\begin{proposition}[Barren leaves]
\label{prop:ancestral-value-irrelevance}
Consider a BN \(G\) and an R-MAP query
\(\argmax_\u \pr(\e_1\cond\u,\e_2)\). Let \(Z\) be a variable in \(G\).
If \(Z\notin\anc_G(\U\cup\E_1\cup\E_2) \cup \U\cup\E_1\cup\E_2\), then the value of \(\pr(\e_1\cond\u,\e_2)\)
does not depend on the CPT of \(Z\), \(\theta_{Z\mid\Pa(Z)}\), for every unit \(\u\).
\end{proposition}
This follows from the well-known BN pruning method~\citep{pearlBNbook,DarwicheBook09}.
For a causal objective \(L(\u)\) in
Equation~\ref{eq:causal-objective-class}, construct the objective
model \(G^\obj\) and its equivalent R-MAP query \(\argmax_\u \pr(\e_1\cond\u,\e_2)\).
All nodes in \(G^\obj\) outside the ancestral closure of
\(\U\cup\E_1\cup\E_2\) can be pruned without changing the R-MAP scores.

\paragraph{Proof of Proposition~\ref{prop:ancestral-value-irrelevance}.}
Let \(\A=\anc_G(\U\cup\E_1\cup\E_2)\cup\U\cup\E_1\cup\E_2\).
Marginalizing the BN factorization over variables outside \(\A\), in reverse
topological order, eliminates each corresponding CPT by normalization.
Hence
\[
 \pr(\a)=\prod_{V\in\A}\pr(v\cond\pa(V)).
\]
Under the stated condition, \(Z\notin\A\), so this marginal does not
involve \(\theta_{Z\mid\Pa(Z)}\). Neither
\(\pr(\e_1,\u,\e_2)\) nor \(\pr(\u,\e_2)\) depends on this CPT.
Their ratio, whenever defined, is therefore unchanged. This establishes
value irrelevance and consequently argmax irrelevance. \qed

\begin{proposition}[Root-unit variables]
\label{prop:root-unit-value-irrelevance}
Consider an SCM \(G\) and a causal objective \(L(\u)\) in
Equation~\ref{eq:causal-objective-class}.
If \(Z\in\U\) is an exogenous unit variable, then the value of
\(L(\u)\) does not depend on its PMF \(\theta_Z\), for every unit \(\u\).
Thus \(\theta_Z\) is value-irrelevant and hence argmax-irrelevant.
\end{proposition}

\paragraph{Proof of Proposition~\ref{prop:root-unit-value-irrelevance}.}
Fix a candidate \(\u\), and let \(z\) be its assignment to the root
variable \(Z\in\U\). Let \(\mathbf R\) denote the remaining exogenous
variables. With all other parameters fixed, their joint PMF \(q(\mathbf r)\)
is fixed and the exogenous distribution factorizes as
\(\theta_Z(z)q(\mathbf r)\).
For component \(i\) of Equation~\ref{eq:causal-objective-class}, write
\(A_i\) for the counterfactual event
\((\y^{(i)}_{\x^{(i)}},\w^{(i)}_{\v^{(i)}})\) and
\(B_i\) for the factual event \((\o^{(i)},\u)\).
The structural equations determine both events from \((z,\mathbf r)\).
Since \(B_i\) fixes \(Z=z\),
\[
 \pr(A_i\cond B_i)
 =\frac{\theta_Z(z)\sum_{\mathbf r}q(\mathbf r)
       \mathbf 1\{A_i,B_i\text{ hold at }(z,\mathbf r)\}}
       {\theta_Z(z)\sum_{\mathbf r}q(\mathbf r)
       \mathbf 1\{B_i\text{ holds at }(z,\mathbf r)\}}.
\]
Whenever the conditioning event has positive probability, the factor
\(\theta_Z(z)\) cancels. Each conditional counterfactual probability is
therefore independent of \(\theta_Z\), as is their weighted sum \(L(\u)\).
Every candidate's score, and hence the set of maximizing units, is unchanged.
\qed

\subsection{Proof of Theorem~\ref{thm:boundary-check-rmap}}
\label{app:boundary-rmap-proof}
Write $\theta$ for the completion $\theta_{\M}$. Let
$\Omega=\prod_{j=1}^m\Delta_j$ be the product of the missing-row
probability simplexes, and let $\mathcal V$ be its finite set of product
vertices. Candidate units range over a fixed finite set. All conditional
probabilities below are defined by the positivity assumption in
Section~\ref{sec:boundary-rmap}, including at the vertices.

\paragraph{A common denominator factor.}
We first show that either graphical condition gives
\begin{equation}
 \pr_\theta(\u,\e_2)=c_{\u}d(\theta),
 \qquad c_{\u}>0,\quad d(\theta)>0,
 \label{eq:boundary-denominator-factor}
\end{equation}
where $c_{\u}$ is independent of all missing parameters and $d(\theta)$
is independent of the candidate unit.

Under Condition 1, the root-unit CPTs are known, so $\pr(\u)$ is fixed.
The graphical independence $\U\perp_G\E_2$ holds for every completion.
Thus Equation~\ref{eq:boundary-denominator-factor} holds with
$c_{\u}=\pr(\u)$ and $d(\theta)=\pr_\theta(\e_2)$.

Under Condition 2, consider changing one unknown CPT while keeping all
other CPTs fixed. If $Z\notin\operatorname{An}_G(\U\cup\E_2)$,
ancestral marginalization shows that this change leaves
$\pr_\theta(\U,\e_2)$ unchanged. Otherwise,
$Z\perp_G\U\mid\E_2$. We show that the conditional distribution
$\pr_\theta(\U\mid\e_2)$ is unchanged, including when either CPT is
deterministic.

Introduce an auxiliary binary root $I$ with positive prior and the single
outgoing edge $I\to Z$. The CPT of $Z$ selects the first or second
specification according to $I$. In this augmented graph,
$I\perp\U\mid\E_2$: an active path from $I$ to $\U$ would start
with $I\to Z$, and removing that first edge would give an active path
from $Z$ to $\U$ in $G$, contradicting the assumed separation.
Conditioning on either value of $I$ recovers the corresponding BN.
Since $\pr(\e_2\mid I=i)>0$ under both specifications, d-separation
therefore implies that both BNs have the same distribution of
$\U\mid\e_2$. This argument does not divide by any CPT entry and thus
also applies to zero entries at boundary completions.

Any two completions can be connected by successively changing their
unknown CPTs. Each intermediate completion lies in $\Omega$ and satisfies
the positivity assumption. Hence $\pr_\theta(\U\mid\e_2)$ is fixed
throughout $\Omega$. Taking
$c_{\u}=\pr_\theta(\u\mid\e_2)$ and
$d(\theta)=\pr_\theta(\e_2)$ proves
Equation~\ref{eq:boundary-denominator-factor} under Condition 2.

\paragraph{Interpolation from deterministic completions.}
A BN joint probability is affine in each missing CPT row separately:
every complete assignment contributes a product containing at most one
entry from each row. Consequently, for any two candidates $\u$ and
$\u'$, the function
\[
 h_{\u,\u'}(\theta)
 =\frac{\pr_\theta(\e_1,\u,\e_2)}{c_{\u}}
  -\frac{\pr_\theta(\e_1,\u',\e_2)}{c_{\u'}}
\]
is multi-affine. Equation~\ref{eq:boundary-denominator-factor} gives
\[
 \pr_\theta(\e_1\mid\u,\e_2)
 -\pr_\theta(\e_1\mid\u',\e_2)
 =\frac{h_{\u,\u'}(\theta)}{d(\theta)}.
\]
Thus this probability difference and $h_{\u,\u'}$ have the same sign.

For a product vertex $v$, let $a_j(v)$ be the state assigned probability
one by its $j$th row, and set
$\lambda_v(\theta)=\prod_{j=1}^m\theta_j(a_j(v))$.
Independent row normalization gives $\lambda_v(\theta)\geq0$ and
$\sum_{v\in\mathcal V}\lambda_v(\theta)=1$. Successive affine
interpolation in each row yields
\begin{equation}
 h_{\u,\u'}(\theta)
 =\sum_{v\in\mathcal V}\lambda_v(\theta)h_{\u,\u'}(v).
 \label{eq:boundary-interpolation}
\end{equation}
If the same unit $\u^*$ is uniquely optimal at every boundary completion,
then $h_{\u^*,\u}(v)>0$ for every $v\in\mathcal V$ and every competitor
$\u\ne\u^*$. Equation~\ref{eq:boundary-interpolation} preserves strict
positivity, so $\u^*$ is uniquely optimal throughout $\Omega$.
Conversely, a unit that is uniquely optimal throughout $\Omega$ is
uniquely optimal at its vertices, since $\mathcal V\subseteq\Omega$.
This proves Theorem~\ref{thm:boundary-check-rmap} under the unique-optimum
convention of the main text.

\paragraph{Extension to ties.}
The same proof establishes the version used when retaining entire argmax
sets. If every vertex has the same maximizing set $A$, comparisons
between members of $A$ are zero at every vertex, while comparisons of a
member against a nonmember are strictly positive. Interpolation preserves
both properties, giving exactly the set $A$ at every completion. The
converse again follows from $\mathcal V\subseteq\Omega$.

\subsection{Proof of Theorem~\ref{thm:boundary-unit-selection}}
\label{app:boundary-causal-proof}
Write $\M_{test}=\M\setminus(\U\cup\O)$. Every root in
$\M\setminus\M_{test}$ is fixed by $\u$ or the common evidence $\o$.
Its PMF contributes the same factor to the numerator and denominator of
each objective component and therefore cancels. Fix these PMFs at
arbitrary representative values, and let $\theta$ denote the remaining
PMFs $\theta_{\M_{test}}$ for the argument below.

We use the original SCM parameterization, with one independently varying
PMF for each remaining unknown exogenous root. Let $\mathbf R$ denote all
original exogenous variables. Fixed structural functions determine every
factual and counterfactual event from a single assignment $\mathbf r$, so
\[
 \pr_\theta(\mathcal H_i,\o,\u)
 =\sum_{\mathbf r}
   \mathbf1\{\mathbf r\text{ induces }\mathcal H_i,\o,\u\}
   \prod_{R\in\mathbf R}\pr_\theta(r_R).
\]
Each original PMF appears once in each product, regardless of how many
counterfactual worlds occur in $\mathcal H_i$. Hence these joint
probabilities, and their known linear combination
\[
 B_{\u}(\theta)
 =\sum_i\alpha_i\pr_\theta(\mathcal H_i,\o,\u),
\]
are affine in each unknown PMF separately. The coefficients $\alpha_i$
may have either sign. Copies of the same exogenous root are not assigned
independent parameters.

All objective terms share the same factual conditioning event. Therefore,
\[
 L_\theta(\u)
 =\frac{B_{\u}(\theta)}{\pr_\theta(\u,\o)}.
\]
Its denominator is an ordinary factual marginal on the original SCM.
An unknown root outside $\anc_G(\U\cup\O)$ leaves this
marginal unchanged. For each remaining unknown root, the theorem
assumes $Z\perp_G\U\mid\O$. The auxiliary-root argument in
Appendix~\ref{app:boundary-rmap-proof} applies to the factual BN,
including its deterministic structural CPTs. It follows that
$\pr_\theta(\U\mid\o)$ is independent of every remaining unknown PMF,
and hence
\[
 \pr_\theta(\u,\o)=c_{\u}\pr_\theta(\o),
 \qquad c_{\u}>0,
\]
where $c_{\u}$ is fixed throughout the remaining completion domain and
$\pr_\theta(\o)>0$ whenever the conditional score is defined.

Consequently, for any two candidates,
\[
 L_\theta(\u)-L_\theta(\u')
 =\frac{B_{\u}(\theta)/c_{\u}
             -B_{\u'}(\theta)/c_{\u'}}{\pr_\theta(\o)}.
\]
The numerator is multi-affine in the remaining original unknown PMFs and the
denominator is positive. Applying the interpolation argument of
Appendix~\ref{app:boundary-rmap-proof} to $\Omega_{\M_{test}}$ proves
sufficiency: any unit that maximizes at every relevant product vertex
continues to maximize at every completion. Since the unit scores do not
depend on the PMFs in $\M\setminus\M_{test}$, agreement at all vertices
of $\Omega_\M$ is equivalent to agreement at all vertices of
$\Omega_{\M_{test}}$. Strict comparisons similarly preserve a unique
optimum, and zero/strict comparisons preserve an identical full argmax
set. Necessity follows because the vertices are themselves completions.
This proves
Theorem~\ref{thm:boundary-unit-selection} without treating shared PMF
copies as independent unknown rows in an objective model.

To connect the certificate to the original mixture-node reduction, let
$F_\theta=aL_\theta+b$ with $a>0$ be a nonnegative normalized objective
represented by that construction. At every admissible completion, each
component copy $Z^{(i)}$ receives the same original PMF $\theta_Z$.
The reduction gives
\[
 \pr^{\obj}_{\theta}(\e_1\mid\widehat\u,\e_2,\Lambda=1)
 =F_\theta(\u),
\]
where $\widehat\U=\U$ and $\Lambda$ is empty for root units. For internal
units, $\widehat\U$ is the auxiliary optimized node and $\Lambda=1$
enforces equality of the factual unit copies across components. Thus the
same vertex test can be evaluated by R-MAP on the original objective model.
This is not an application of Theorem~\ref{thm:boundary-check-rmap} to
independently varying component copies. For example, with root units and
$n$ identical factual contexts, the raw objective-model denominator contains
$\pr(\u)\pr_\theta(\o\mid\u)^n$; the repeated factors cancel in the
mixture identity above. The denominator $\pr_\theta(\u,\o)$ used in this
proof is the original SCM marginal.

\paragraph{Proof of Corollary~\ref{cor:boundary-causal-special}.}
Here $\O=\emptyset$ and $\U$ consists of roots. Every
$Z\in\M_{test}$ is a distinct root and therefore cannot be an ancestor
of $\U$. Thus the first disjunct of
Equation~\ref{eq:boundary-causal-graph} holds, and
Theorem~\ref{thm:boundary-unit-selection} gives the result.

Different factual conditioning events across
objective terms need not yield a common denominator, so the theorem
does not assert a boundary certificate in that setting.

\subsection{Additional Cases of the Boundary Test}
\label{app:boundary-additional-cases}
Theorem~\ref{thm:boundary-unit-selection} also makes the boundary test
necessary and sufficient in the following cases:
\begin{enumerate}
 \item The unit variables $\U$ are roots, and no evidence variable in
 $\O$ is a descendant of $\U$ in $G$. Examples include
 $L(u)=\pr(y_x\cond y',u)$ when $Y$ is not a descendant of $U$, and
 $L(u)=\pr(y_x\cond x',u)$ when $X$ is not a descendant of $U$.
 \item The objective $L$ has no evidence, the unit variables $\U$ may be
 internal, and no missing-PMF variable $Z\in\M$ is an ancestor of $\U$.
 An example is $L(u)=\pr(y_x,y'_{x'}\cond u)$ under this condition.
\end{enumerate}

In the first case, each $Z\in\M_{test}$ is a root, and neither $Z$ nor
any evidence variable is a descendant of the root units. Hence
$\U\perp_G(Z,\O)$ and $Z\perp_G\U\mid\O$, satisfying the second
disjunct of Equation~\ref{eq:boundary-causal-graph}.
In the second case, $\O=\emptyset$ and every $Z\in\M_{test}$ is excluded
from $\anc_G(\U)$, satisfying the first disjunct.

\section{Limits of Boundary Tests for Causal Objectives}
\label{app:boundary-causal-limits}
The two examples below use the same partially specified SCM and the same
known mechanisms. Only the coefficients of its two-component objective
change. They distinguish two tests: enumerating vertices of the original
PMF space and independently enumerating vertices of all PMF copies in the
objective model.

\begin{figure}[t]
 \centering
 \begin{subfigure}[b]{.30\textwidth}
  \centering
  \includegraphics[width=\linewidth]{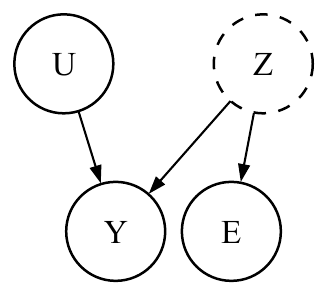}
  \caption{Original SCM $G$.}
 \end{subfigure}\hfill
 \begin{subfigure}[b]{.66\textwidth}
  \centering
  \includegraphics[width=\linewidth]{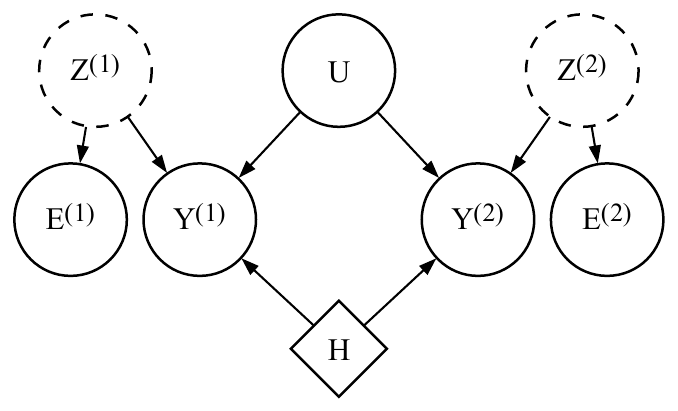}
  \caption{Relevant nodes of $G^\obj$.}
 \end{subfigure}
 \caption{The counterexamples share one original SCM and a two-component
 objective model. Dashed roots have unknown PMFs. The two objective-model
 roots $Z^{(1)},Z^{(2)}$ have the same PMF $t$ in every admissible completion;
 this parameter tie is not an edge. Known noise roots are suppressed.}
 \label{fig:boundary-causal-limits}
\end{figure}

\paragraph{Shared model and objective-model reduction.}
Figure~\ref{fig:boundary-causal-limits} shows the relevant graphs. The
binary variables $U$ and $Z$ are independent exogenous roots, with
$\pr(U=0)=\pr(U=1)=1/2$ and unknown $t=\pr(Z=1)\in[0,1]$.
The CPTs induced by the known endogenous mechanisms are
\[
\begin{array}{c|cc}
 & \multicolumn{2}{c}{\pr(E\mid Z)}\\
 Z & E=0 & E=1\\\hline
 0 & 3/4 & 1/4\\
 1 & 1/4 & 3/4
\end{array}
\qquad
\begin{array}{cc|cc}
 & & \multicolumn{2}{c}{\pr(Y\mid U,Z)}\\
 U & Z & Y=0 & Y=1\\\hline
 0 & 0 & 1 & 0\\
 0 & 1 & 1 & 0\\
 1 & 0 & 0 & 1\\
 1 & 1 & 3/4 & 1/4
\end{array}.
\]
Independent known exogenous noise roots entering $E$ and $Y$ are omitted
from the graphs. For an explicit deterministic SCM realization, take both
noise roots to be uniform on four states. Set $E=1$ for one noise state
when $Z=0$ and for three noise states when $Z=1$; set $Y=1$ when
$(U,Z)=(1,0)$, or when $(U,Z)=(1,1)$ and the $Y$-noise root is in one
specified state. Thus all endogenous structural functions are fixed, and
only the original PMF of $Z$ is missing. Both states of $E$ have positive
probability for every $t\in[0,1]$.

For positive weights $a,b$, consider
\begin{equation}
 L^{a,b}_t(u)
 =a\pr_t(Y=1\mid U=u,E=1)
  +b\pr_t(Y=0\mid U=u,E=0).
 \label{eq:boundary-causal-limits-objective}
\end{equation}
Both components refer to the same evidence variable but to different
\emph{instantiations}. In the original mixture-node reduction, the root
$H$ chooses the first or second component with probabilities
$a/(a+b)$ and $b/(a+b)$. The R-MAP query conditions on
$E^{(1)}=1,E^{(2)}=0$ and queries $Y^{(1)}=1,Y^{(2)}=0$; its score is
$L^{a,b}_t(u)/(a+b)$ when both copies of $Z$ use the original PMF $t$.
When $H$ selects a component, the outcome copy in the other component
is fixed to its queried state by the mixture construction.
The original graph satisfies $Z\perp_G U\mid E$, and the objective graph
satisfies $Z^{(i)}\perp_{G^\obj}U\mid E^{(1)},E^{(2)}$ for $i=1,2$.

For later calculations, define
\[
 \begin{aligned}
 A(t)&:=\pr_t(Y=1\mid U=1,E=1)
       =\frac{1-t/4}{1+2t},\\
 B(t)&:=\pr_t(Y=1\mid U=1,E=0)
       =\frac{3-11t/4}{3-2t}.
 \end{aligned}
\]
Since $\pr_t(Y=1\mid U=0,E=e)=0$ for either evidence state,
$L^{a,b}_t(0)=b$ and $L^{a,b}_t(1)=aA(t)+b[1-B(t)]$.

\paragraph{Different evidence instantiations invalidate the original-vertex test.}
Choose $(a,b)=(3,2)$. At both original boundary PMFs, $t=0,1$, the
unique optimal unit is $u=1$, but at the interior PMF $t=1/2$ it is
$u=0$:
\[
\begin{array}{c|ccc}
 t & L^{3,2}_t(0) & L^{3,2}_t(1) & \argmax_u L^{3,2}_t(u)\\\hline
 0   & 2 & 3     & 1\\
 1/2 & 2 & 27/16 & 0\\
 1   & 2 & 9/4   & 1
\end{array}.
\]
Thus the common factual evidence \emph{instantiation} in
Theorem~\ref{thm:boundary-unit-selection} cannot be replaced by merely
requiring a common evidence variable. Although $Z\perp_G U\mid E$,
the two component scores have different denominators,
$\pr_t(E=1)$ and $\pr_t(E=0)$; their weighted sum need not retain the
same optimal unit between original PMF vertices.

\paragraph{Independent-copy vertices are sufficient but not necessary.}
Keep exactly the same SCM and CPTs, but choose $(a,b)=(2,1)$. Along the
admissible parameter line $t_1=t_2=t$,
\begin{equation}
 L^{2,1}_t(1)-L^{2,1}_t(0)
 =2A(t)-B(t)
 =\frac{12-35t+26t^2}{4(1+2t)(3-2t)}>0
 \qquad(0\leq t\leq1),
 \label{eq:boundary-causal-limits-positive}
\end{equation}
since its numerator is
$26(t-35/52)^2+23/104>0$. Hence $u=1$ is uniquely optimal
for \emph{every} parametrization of the original SCM.

Now temporarily allow the objective-model copies to have independent
PMFs $t_i=\pr(Z^{(i)}=1)$. The enlarged product space has the four
vertices $(0,0),(0,1),(1,0),(1,1)$. At the mixed vertex $(t_1,t_2)=(1,0)$,
\[
 \widetilde L^{2,1}_{1,0}(0)=1,
 \qquad
 \widetilde L^{2,1}_{1,0}(1)
 =2\cdot\frac14+\pr(Y=0\mid U=1,Z=0)=\frac12.
\]
This vertex selects $u=0$, whereas the two admissible diagonal vertices
and all their intermediate completions select $u=1$. The mixed vertex
does not represent any parametrization of the original SCM: its two
copies assign different PMFs to the same original root $Z$.
Theorem~\ref{thm:boundary-check-rmap} applies to the enlarged product
space, so agreement at \emph{all} copy-wise product vertices would indeed
be sufficient for identifiability on the original tied subspace. This
example proves that such agreement is not necessary.

\section{A Root-Unit Benefit Example}
\label{app:boundary-benefit-example}
For the partially-specified version used in Section~\ref{sec:boundary-unit-selection},
Figure~\ref{fig:parametric-causal}(a) has independent binary exogenous roots
$U$ and $Z$, with $\pr(U=0)=\pr(U=1)=1/2$ and the only missing PMF
$\pr_\theta(Z=1)=\theta$, $\pr_\theta(Z=0)=1-\theta$. The endogenous variables are binary
and have the following known deterministic functions:
\[
\begin{array}{cc|c|cc}
U&Z&f_X(U,Z)&f_Y(0,U,Z)&f_Y(1,U,Z)\\\hline
0&0&0&1&0\\
0&1&1&0&0\\
1&0&1&0&1\\
1&1&0&1&1
\end{array}
\]
Thus $X=f_X(U,Z)=U\oplus Z$ and $Y=f_Y(X,U,Z)$. The potential
outcomes are $Y_{X=0}=f_Y(0,U,Z)$ and $Y_{X=1}=f_Y(1,U,Z)$, so the four
$(u,z)$ rows have response types $(Y_{X=1},Y_{X=0})=(0,1),(0,0),(1,0),(1,1)$,
respectively. The two-component benefit objective in
Section~\ref{sec:technical-background} consequently gives
\[
L_\theta(0)=0,\qquad
L_\theta(1)=\frac23(1-\theta)+\frac13\theta=\frac{2-\theta}{3}.
\]

For completeness, Figure~\ref{fig:parametric-causal}(b) shows every node
of the two-component objective model. Its independent roots are the
shared unit $U$, the selector $H$, and $Z^1,Z^2$. Their PMFs are
$\pr(U=0)=\pr(U=1)=1/2$, $\pr(H=1)=2/3$, $\pr(H=2)=1/3$, and
$\pr_\theta(Z^i=1)=\theta$ for $i=1,2$. In particular, the two copies of $Z$
have independent draws but a \emph{tied} PMF. Component $i$ has two
intervention-world treatment nodes, deterministically fixed to
$X_1^i=1$ and $X_2^i=0$, and corresponding outcome nodes
$Y_1^i$ and $Y_2^i$. There is no factual-world copy because the
benefit function has no factual evidence. All four outcome CPTs are
specified by
\[
\pr_\theta^{\obj}\!\left(Y_j^i=y\mid
 U=u,Z^i=z,X_j^i=x,H=h\right)
=
\begin{cases}
\mathbf{1}\{y=f_Y(x,u,z)\},&h=i,\\
\mathbf{1}\{y=c_j^i\},&h\ne i,
\end{cases}
\]
where $(c_1^1,c_2^1)=(1,0)$ and
$(c_1^2,c_2^2)=(1,1)$. Thus, when $H=i$, the selected
component uses the original structural function and the other
component's outcomes are fixed to its queried states. This lists the
PMFs and CPTs for every node in the objective model.

Let $\mathbf{x}$ denote the four fixed treatment assignments and let
$\mathbf{y}$ denote
$Y_1^1=1,Y_2^1=0,Y_1^2=1,Y_2^2=1$.
The corresponding R-MAP score is
\[
\begin{aligned}
\pr_\theta^{\obj}(\mathbf{y}\mid U=u,\mathbf{x})
&=\frac23\pr_\theta(Y_{X=1}=1,Y_{X=0}=0\mid U=u)\\
&\quad+\frac13\pr_\theta(Y_{X=1}=1,Y_{X=0}=1\mid U=u)\\
&=L_\theta(u).
\end{aligned}
\]
At the two vertices of the original PMF space, the score pairs for
$(u=0,u=1)$ are $(0,2/3)$ and $(0,1/3)$. The enumeration uses the
two tied assignments $(\pr^{\obj}(Z^1=1),\pr^{\obj}(Z^2=1))=(0,0)$ and
$(1,1)$, corresponding to $\theta=0$ and $\theta=1$; it does not include
independently chosen mixed assignments.

\section{Two-Stage Identifiability Test}
\label{app:two-stage-algorithm}
The input is a PSCM $\langle G,\theta_\K\rangle$, its missing exogenous PMFs $\theta_\M$, and a causal objective $L$ in Equation~\ref{eq:causal-objective-class}. We assume the components of $L$ share an evidence instantiation $\o$, all relevant conditional scores are defined, and the PMFs left after the first stage satisfy Equation~\ref{eq:boundary-causal-graph}. The last condition specifies the class on which the boundary test is exact; failure to establish it is inconclusive, rather than a negative identifiability result. The output on this class is \textsc{true} if some unit maximizes $L$ for every $\theta_\M\in\Omega_\M$, and \textsc{false} otherwise.

\begin{algorithm}[H]
\caption{Optimal-unit identifiability from a PSCM}
\label{alg:two-stage-identifiability}
\begin{algorithmic}[1]
\Require $G,\theta_\K,\M,L$ satisfying the conditions above
\Ensure \textsc{true} iff the optimal unit is identifiable
\State Construct the objective model $G^\obj$ and its R-MAP query as in Section~\ref{sec:technical-background}.
\State $\A\gets\M\cap(\U\cup\O)$; $\B\gets\M\setminus\A$.
\For{each $Z\in\B$ whose PMF passes a certificate in Section~\ref{sec:structural-irrelevance}}
  \State $\A\gets\A\cup\{Z\}$; $\B\gets\B\setminus\{Z\}$.
\EndFor
\State Fix $\theta_\A$ to any admissible PMFs for which the scores are defined, identically in all copies.
\State $C\gets\operatorname{dom}(\U)$.
\For{each $\theta_\B\in\VV(\Omega_\B)$}
  \State Set every copy of each $Z\in\B$ to the same boundary PMF $\theta_Z$.
  \State $C\gets C\cap\argmax_\u\pr^{\obj}_{\theta_\A,\theta_\B}(\e_1\mid\u,\e_2)$ using \texttt{RMAP\_VE}, retaining ties.
  \If{$C=\emptyset$}
    \State \Return \textsc{false}.
  \EndIf
\EndFor
\State \Return \textsc{true}.
\end{algorithmic}
\end{algorithm}

The first stage uses only certificates that establish argmax irrelevance uniformly over the remaining PMF space. For a root in $\U\cup\O$, value irrelevance follows from Proposition~\ref{prop:root-unit-value-irrelevance}. Therefore, fixing $\theta_\A$ preserves the full argmax set at every $\theta_\B$. The CSI graphs are used to certify irrelevance; the second stage evaluates the original objective model with its PMFs completed, rather than treating a context-specific graph as a freely parametrized model. Each boundary completion of the original SCM must also be \emph{consistent} in the objective model: all copies of one exogenous variable receive the same PMF.

By Theorem~\ref{thm:boundary-unit-selection}, a unit is optimal at every completion of $\theta_\B$ if and only if it is optimal at every joint boundary completion. The algorithm maintains the intersection $C$ of these boundary argmax sets. It returns \textsc{true} exactly when this intersection is nonempty. Retaining ties matters: comparing one arbitrarily chosen winner at each boundary point could incorrectly return \textsc{false} when a different unit is optimal at all points.

Let $b=|\VV(\Omega_\B)|=\prod_{Z\in\B}|\operatorname{dom}(Z)|$, since each unknown exogenous PMF has one row. Let $N$ be the number of variables in $G^\obj$, $d$ the maximum state cardinality, and $w$ the induced width of a $\U$-constrained elimination order on $G^\obj$. A tie-preserving \texttt{RMAP\_VE} pass takes $O(Nd^{w+1})$ time and $O(Nd^{w+1})$ space in the standard tabular implementation~\citep{HuangDarwiche2023UnitSelection}. Thus the total time is $O(T_{\rm screen}+bNd^{w+1})$, where $T_{\rm screen}$ is the cost of the graphical and CSI certificates, and the passes can reuse $O(Nd^{w+1}+|\operatorname{dom}(\U)|)$ space. The product $b$ counts PMFs of original exogenous variables, not their copies in $G^\obj$.

\end{document}